%% file: main.tex
\documentclass[10pt,twocolumn,letterpaper]{article}

\usepackage[pagenumbers]{cvpr} 

\input{preamble}
\definecolor{cvprblue}{rgb}{0.21,0.49,0.74}

\usepackage{graphicx}
\usepackage{amsmath}
\usepackage{amssymb}
\usepackage{booktabs}
\usepackage{enumitem}
\usepackage{colortbl}
\usepackage{multirow}
\usepackage{wrapfig}
\usepackage{makecell}
\usepackage{marvosym}
\usepackage[accsupp]{axessibility}
\usepackage{footnote}
\usepackage{comment}
\usepackage{xcolor}
\usepackage{soul, color}

\usepackage{algorithm}
\usepackage{algorithmicx}
\usepackage{algpseudocode}
\usepackage{arydshln} 
\usepackage[
  separate-uncertainty = true,
  multi-part-units = repeat
]{siunitx}

\usepackage[most]{tcolorbox}

\newtcolorbox{promptbox}[1]{
    enhanced,
    breakable,
    colback=blue!2,
    colframe=blue!45!black,
    colbacktitle=blue!8,
    coltitle=blue!40!black,
    fonttitle=\bfseries,
    title={#1},
    boxrule=0.5pt,
    arc=1mm,
    left=2mm,
    right=2mm,
    top=1.5mm,
    bottom=1.5mm,
    before skip=5pt,
    after skip=8pt
}

\usepackage[pagebackref,breaklinks,colorlinks,allcolors=cvprblue]{hyperref}

\def\confName{CVPR}
\def\confYear{2027}

\usepackage{xspace}
\newcommand{\nickname}{EmbodiEvo\xspace}

\title{\nickname: Continual Experience Evolution for Self-Improving Embodied Agents}

\author{
Zhifeng Gu$^{1,2}$ \quad Ying Chen$^{2}$ \quad Zhe Hu$^{2}$ \quad Rui Jiang$^{2}$ \quad Zhengjie Zhang$^{2}$ \\ Lei Yi$^{2}$ \quad Wenwei Zhang$^{2}$ \quad Yixiao Ge$^{2}$ \quad Bing Wang$^{1\dagger}$ \\
$^{1}$Spatial Intelligence Group, The Hong Kong Polytechnic University \\
$^{2}$XPENG Robotics \\
{\tt\small zhifeng.gu@connect.polyu.hk, bingwang@polyu.edu.hk}
}

\begin{document}

	

\maketitle

\let\thefootnote\relax
\footnotetext{$^{\dagger}$: Corresponding author.}

\input{sec/0_abstract}

\section{Introduction}
\label{sec:intro}

\input{sec/1_introduction}

\section{Related Work}
\label{sec:literature}

\input{sec/2_literature}

\section{Method}
\label{sec:method}

\input{sec/3_method}

\section{Experiments}
\label{sec:experiments}

\input{sec/4_experiments}

\section{Conclusion}

\input{sec/5_conclusion}




\smallskip
\smallskip
\noindent\textbf{Acknowledgments.}
This work is supported in part by the Natural Science Foundation of China
(42671592, 42301520), the Research Grants Council of Hong Kong
(25206524, 15212925).


{
    \small
    \bibliographystyle{ieeenat_fullname}
    \bibliography{main}
}

\clearpage

\maketitlesupplementary

\input{sec/6_appendix}

\end{document}

%% file: sec/0_abstract.tex
\begin{abstract}

As environments and task demands change, previously useful experience may become less effective, requiring embodied agents to continually evolve their stored experience.
Experiences are inherently interdependent: revising one can alter when and how others apply, calling for experiences and their relations to evolve together.
We present \textbf{\nickname}, a self-improvement framework that uses execution feedback to drive continual experience evolution. 
At its core is a Compositional Experience Graph that explicitly represents experiences and their relations.
State-Grounded Experience Composition retrieves paths connecting current and target states, composing experiences from different tasks to guide execution in new tasks.
Joint Experience Evolution uses execution trajectories and usage feedback to jointly plan updates to experiences and their relations while accounting for their dependencies.
Extensive experiments demonstrate that \nickname continually improves held-out task success, outperforming the strongest baselines by 9.0\%, 5.7\%, and 10.0\% on EB-Habitat, EB-ALFRED, and EmbodiedCLBench benchmarks, respectively.


\end{abstract}

%% file: sec/1_introduction.tex

A long-term goal of agentic robotics is to build robot-use agents that can self-evolve through continued interaction with the world \citep{parisi2019continual, meng2025preserving, huang2026embodiedclbench}.
Sustained improvement relies on \emph{experience} acquired from past task executions to guide future tasks \citep{wang2023voyager, shinn2023reflexion, zhao2024expel}.
However, changes in task conditions alter the applicability of previously useful experience, while repeated use reveals its limitations even under familiar conditions.
This calls for \emph{continual experience evolution}, the addition, revision, and removal of experiences based on execution feedback \citep{wang2026shaper, liang2026robofoundry}.

\begin{figure}[t]
\centering
\includegraphics[width=1.0\columnwidth]{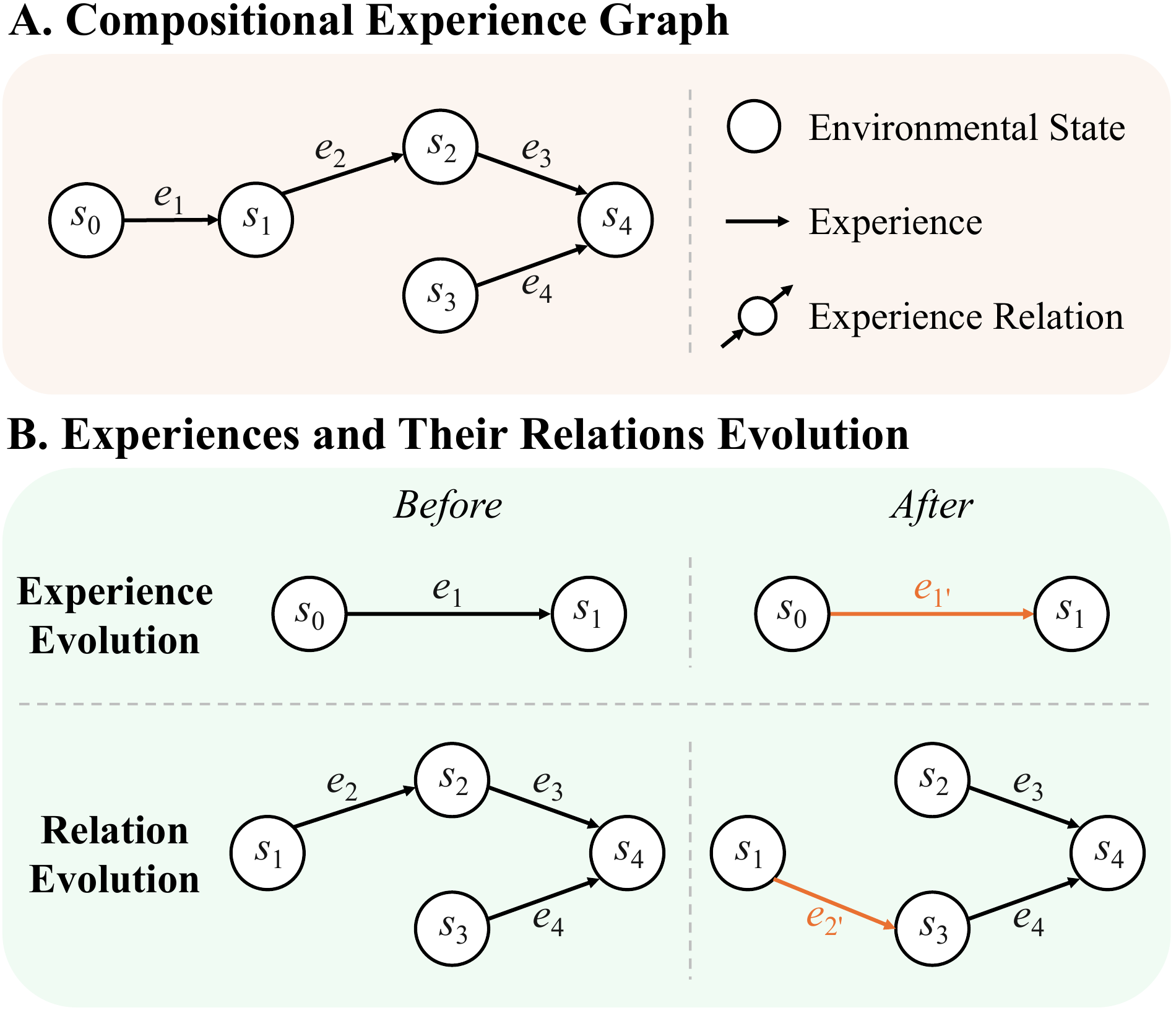}
\caption{
\textbf{A. Compositional Experience Graph (CEG).}
Nodes represent environmental states capturing background, object, and embodiment states. Edges represent experiences, \textit{i.e.}, reusable execution knowledge for state transitions. 
A shared node connecting multiple edges defines relations among the corresponding experiences.
\textbf{B. Experiences and Their Relations Evolution.}
Experience evolution updates individual experiences while preserving their edge endpoints, whereas relations evolution changes how experiences are connected through shared state nodes.
}
\label{fig:teaser}
\end{figure}


Recent work has distilled execution trajectories into reflections and guidelines \citep{shinn2023reflexion, zhao2024expel}, reusable skills \citep{wang2023voyager, ni2026trace2skill}, and procedural workflows and transferable experiences \citep{wang2024awm, cao2025reme, gu2026embodiexp}.
Further studies have explored organizing experience through structured memory systems \citep{tang2025agentkb, ma2026brainmem} and graph-based representations \citep{li2026graphofskills, lu2026proceduralgraphs, jin2026exg}, while others continually evolve stored experience based on execution feedback \citep{ju2026embodiskill, wang2026shaper, bai2026PRACTICE}.
However, experiences are inherently \emph{interdependent} \citep{jin2026exg, li2026graphofskills}: individual experiences capture reusable execution knowledge, while their relations describe how the use of one experience depends on others \citep{zhu2026evoweave, gu2026embodiexp}.
Consequently, evolving one experience can affect other experiences through these relations.
This raises a core question: \emph{how can execution feedback drive the continual joint evolution of experiences and their relations?}


Achieving such continual joint evolution poses two critical challenges.
The \textbf{first} challenge is obtaining sufficient evidence to evaluate stored experiences across successive task executions.
Extracting new experiences from trajectories alone does not reveal which stored experiences were actually used and how they performed, so their evolution also requires evidence of their use and observed outcomes.
The \textbf{second} challenge is coordinating updates to experiences and their relations.
Execution feedback reflects the intertwined effects of experiences and their relations, making it difficult to identify which aspects require evolving, while changes to either may also affect related experiences.


To address these challenges, we propose \textbf{\nickname}, a self-improving framework that closes the loop between experience-guided task execution and feedback-driven experience evolution. 
Stored experiences evolve based on experiences extracted from new trajectories and feedback from experience-use records, and then guide subsequent task execution.
At its core is a \emph{Compositional Experience Graph} (CEG), a directed state-transition graph that explicitly expresses experiences and their relations, as shown in \cref{fig:teaser}. 
Its nodes represent environmental states, while its edges represent experiences, the reusable execution knowledge needed for the corresponding state transitions.
A state node that connects multiple experience edges represents relations among the corresponding experiences.


We develop two mechanisms to support experience composition and evolution within the CEG.
\emph{State-Grounded Experience Composition} matches the current and target states to CEG nodes and retrieves directed paths of experiences connecting them, enabling flexible composition of stored experiences through shared states.
\emph{Joint Experience Evolution} leverages the CEG's explicit representation of experiences and their relations to evolve both based on execution feedback.
It jointly plans edits to experience edges and state nodes while accounting for their dependencies, then applies them together to update the CEG.


Overall, our contributions are summarized as follows:
\begin{itemize}[leftmargin=*]
\setlength{\itemsep}{1pt}
\setlength{\parsep}{1pt}
\setlength{\parskip}{1pt}

    \item We propose \textbf{\nickname}, a self-improving framework that closes the loop between experience-guided task execution and feedback-driven experience evolution. Its \emph{Compositional Experience Graph} (CEG) is a directed state-transition graph that explicitly represents experiences and their relations for joint evolution.

    \item We develop two complementary mechanisms for using and evolving the CEG: \emph{State-Grounded Experience Composition} composes task-relevant experiences through shared states to guide execution, and \emph{Joint Experience Evolution} evolves experiences and their relations by jointly planning node and edge edits from execution feedback while accounting for their dependencies. 

    \item Extensive experiments demonstrate that \nickname improves held-out task success through continual experience evolution. It achieves success rates of 75.7\%, 79.0\%, and 51.0\% on EB-Habitat, EB-ALFRED, and EmbodiedCLBench benchmarks, respectively, outperforming the strongest baselines by 9.0\%, 5.7\%, and 10.0\%.

\end{itemize}

%% file: sec/2_literature.tex
\begin{figure*}[t]
\centering
\includegraphics[width=1.0\textwidth]{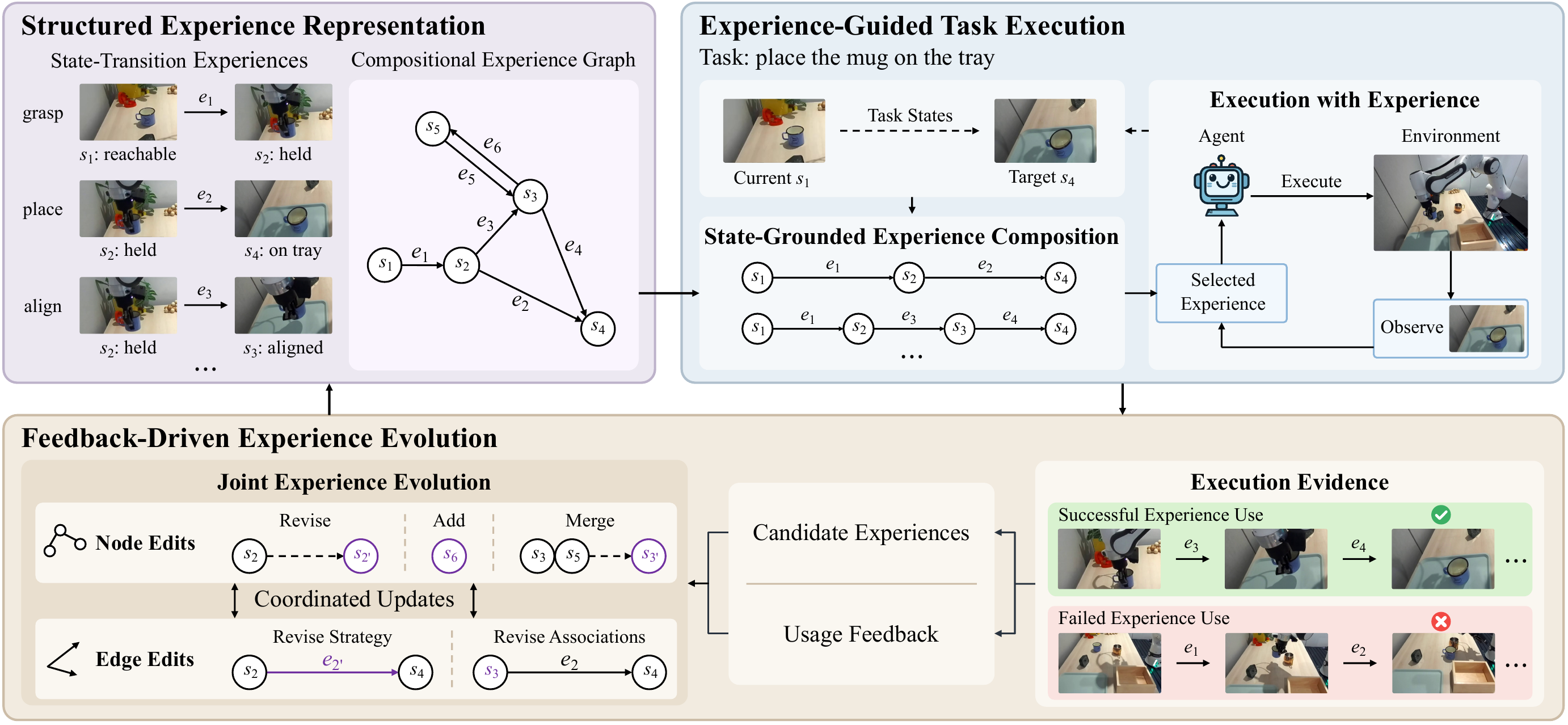}
\caption{
\textbf{Overview of \nickname.}
Given current and target states, the agent retrieves state-grounded graph paths from the CEG to compose experiences for task execution.
After each task batch, candidate experiences extracted from new trajectories and feedback from experience-use records are used to jointly plan node and edge edits, evolving experiences and their relations for subsequent tasks.
}
\label{fig:framework}
\end{figure*}

\subsection{Experience and Skill Learning for Agents}
Agents extract experience from past interactions as reflections and guidelines \citep{shinn2023reflexion,zhao2024expel,tang2025agentkb,ouyang2025reasoningbank}, executable skills \citep{wang2023voyager,tziafas2024lrll}, and procedural workflows \citep{wang2024awm,fang2026memp,ni2026trace2skill}.
AutoGuide \citep{fu2024autoguide} and MuSEAgent \citep{wang2026museagent} associate extracted guidance with execution contexts, while XSkill \citep{jiang2026xskill} distills complementary action-level experiences and task-level skills.
In embodied settings, agents derive environmental knowledge and execution strategies from interaction trajectories \citep{ren2026worldmind,wei2026elite}.
Robot-use agents further turn feedback from code-based robot interaction into reusable skills and execution lessons \citep{li2026embodiedevo}.
EmbodiExp \citep{gu2026embodiexp} extracts subgoal experiences with applicability conditions and verifiable outcomes from successful and failed executions.
\nickname organizes extracted experiences into a shared structure that supports cross-task composition and coordinated evolution.

\subsection{Structured Memory for Agents}
Agent memory retains interaction histories and summaries for subsequent use \citep{park2023generative,packer2023memgpt,zhong2024memorybank,chhikara2025mem0}.
Structured memory organizes this knowledge through explicit associations \citep{xu2025amem,zhang2025gmemory}, with extensions to multimodal, spatial, and hierarchical representations \citep{liu2025memverse,yang2025threedmem,hu2025threedllmmem,wang2024karma,wang2026lmee,ma2026brainmem}.
Procedural Graphs \citep{lu2026proceduralgraphs} connects procedural elements through attributed transition edges, while Graph-of-Skills \citep{li2026graphofskills} represents skills as nodes linked by dependency relations.
EXG \citep{jin2026exg} stores successful and failed experience cases as nodes, with edges encoding similarity and correction relations.
\nickname{} instead represents shared local states as nodes and experiences carrying execution policies as edges, making graph paths explicit compositions of experiences.
Concurrent work EvoWeave \citep{zhu2026evoweave} shares a similar state-transition representation, whereas \nickname couples path-based experience composition with coordinated updates to shared states and the experiences that depend on them.

\subsection{Self-Evolving Agents}
Agent self-evolution spans supporting systems \citep{wang2026shaper,liang2026robofoundry}, execution harnesses \citep{lee2026emho,du2026sera}, and physical experimentation \citep{song2026embodiedrsi}, with benchmarks assessing retention and transfer \citep{wang2026sear,huang2026embodiedclbench}.
Experience-based methods refine contexts and memories \citep{zhang2025ace,cao2025reme,cai2025flex,zhang2026liveevo}, learn memory operations \citep{zhang2026memskill}, and co-evolve skills and policies \citep{xia2026skillrl}.
Embodied approaches refine skills from execution feedback \citep{xie2026mineevolve,liu2026evolvingbrain}, with EmbodiSkill \citep{ju2026embodiskill} distinguishing skill defects from execution lapses and MSCE \citep{tang2026memory} governing memory-to-skill promotion and subsequent evolution.
At the structural level, SkillDAG \citep{bai2026skilldag} revises inter-skill relations, SE-GoS \citep{fu2026segos} optimizes retrieval graphs without modifying skill contents, and Procedural Graphs \citep{lu2026proceduralgraphs} updates topology and transition attributes.
In contrast, \nickname coordinates updates to states and experiences, accounting for their mutual dependencies to keep them consistent as they evolve.

%% file: sec/3_method.tex
\subsection{Problem Formulation}
\label{sec:problem}

Consider an embodied agent $\mathcal A$ that receives a sequence of task instructions and interacts with an environment to complete each task.
For an instruction $\mathcal I$, the agent selects an action $a_t$ based on its observation $o_t$ and interaction history at each step $t$, producing a trajectory
\begin{equation}
    \tau = (\mathcal I,o_1,a_1,\ldots,o_T,a_T,o_{T+1},r),
    \label{eq:trajectory}
\end{equation}
where $T$ is the number of executed actions and $r\in\{0,1\}$ indicates task success.
Our objective is to improve success on subsequent tasks by continually adding, revising and removing experiences from execution feedback, while keeping the underlying model parameters fixed.

\smallskip
\noindent\textbf{State-Transition Experience.}
We represent an experience as reusable execution knowledge for realizing a local state transition:
\begin{equation}
    e_i = \left(c_i,\;s_i^{\mathrm{in}},\;\pi_i,\;s_i^{\mathrm{out}}\right),
    \label{eq:experience}
\end{equation}
where $c_i$ is a retrieval key describing the context where the experience is useful, $s_i^{\mathrm{in}}$ specifies the entry state required for its application, $\pi_i$ encodes a reusable execution strategy, and $s_i^{\mathrm{out}}$ specifies the outcome state expected after successful execution.
The strategy captures effective procedures, corrections to previously observed errors, and actions to avoid in specific states.
The entry and outcome states are local, task-relevant abstractions of the environment, encompassing background, object, and embodiment states.

\smallskip
\noindent\textbf{Compositional Experience Graph.}
We organize state-transition experiences into a \emph{Compositional Experience Graph} (CEG), defined as a directed multigraph
\begin{equation}
    \mathcal G = (\mathcal V,\mathcal E),
    \label{eq:ceg}
\end{equation}
where $\mathcal V$ is the set of nodes representing abstract local environmental states, and $\mathcal E$ is the set of directed experience edges.
Specifically, an experience $e_i=(c_i,s_i^{\mathrm{in}},\pi_i,s_i^{\mathrm{out}})$ is represented as
\begin{equation}
    v_i^{\mathrm{in}}
    \xrightarrow{\;(c_i,\pi_i)\;}
    v_i^{\mathrm{out}},
    \label{eq:experience_edge}
\end{equation}
where $v_i^{\mathrm{in}}$ and $v_i^{\mathrm{out}}$ correspond to its entry state $s_i^{\mathrm{in}}$ and outcome state $s_i^{\mathrm{out}}$, respectively, while $c_i$ and $\pi_i$ are stored as edge attributes.
Semantically equivalent states share a node, while experiences with equivalent endpoints, retrieval keys, and strategies share an edge.
Experiences with different strategies or usage contexts remain separate edges, even when they connect the same pair of nodes.

The topology of the CEG encodes relations among experiences: two experiences are related if their corresponding edges share a state node.
They have a directed compositional relation if the outcome node of one is the entry node of the other, \textit{i.e.}, $v_i^{\mathrm{out}}=v_j^{\mathrm{in}}$, making $e_j$ a candidate for subsequent application after the outcome of $e_i$ is verified.

\smallskip
\noindent\textbf{Continual Experience Evolution.}
Continual experience evolution is implemented through additions, revisions, and removals of state nodes and experience edges in the CEG, thereby jointly updating its experiences and their relations.
The evolution starts from an empty graph $\mathcal G_0=(\varnothing,\varnothing)$.
At round $k$, the current CEG $\mathcal G_k$ is updated using newly collected execution evidence $\mathcal D_k$:
\begin{equation}
    \mathcal G_{k+1}
    = \mathcal U(\mathcal G_k,\mathcal D_k),
    \label{eq:graph_evolution}
\end{equation}
where $\mathcal U$ determines coordinated updates to the state nodes and experience edges according to the evidence, yielding the evolved CEG $\mathcal G_{k+1}$ for the next round.

\subsection{\nickname}
\label{sec:embodievo}

Our framework, \textbf{\nickname}, follows an online self-improvement cycle that alternates between \emph{experience-guided task execution} and \emph{feedback-driven experience evolution} over successive task batches, as shown in \cref{fig:framework} and summarized in \cref{alg:embodievo}.
In batch $k$, the agent executes tasks with the current CEG $\mathcal G_k$ held fixed.
At each planning step, \emph{State-Grounded Experience Composition} retrieves and composes relevant experiences from $\mathcal G_k$ based on the task instruction and the current and target states, as detailed in \cref{sec:experience_composition}.
The experiences guide the agent's subsequent interaction with the environment, during which execution trajectories and experience-use records are collected.

After the batch, candidate state-transition experiences are extracted from the collected trajectories, while the experience-use records provide execution feedback on previously stored experiences.
\emph{Joint Experience Evolution}, detailed in \cref{sec:experience_evolution}, uses both sources to jointly plan node edits $\Delta\mathcal V$ and edge edits $\Delta\mathcal E$, which are then applied together to $\mathcal G_k$ to produce the evolved CEG $\mathcal G_{k+1}$.
The updated CEG then guides task execution in the next batch, closing the loop between experience-guided task execution and feedback-driven experience evolution while keeping the underlying model parameters fixed.

\begin{algorithm}[t]
\caption{\nickname}
\label{alg:embodievo}
\begin{algorithmic}[1]
\Require Agent $\mathcal A$, task sequence
$(\mathcal I_1,\ldots,\mathcal I_N)$,
batch size $B$, retrieval size $K$
\Ensure Evolved CEG $\mathcal G$

\State $\mathcal G \gets (\varnothing,\varnothing),\quad
\mathcal D \gets \varnothing$

\For{$n=1,\ldots,N$}
    \State $(h,\mathcal R_n) \gets
    \Call{InitTask}{\mathcal I_n}$

    \While{task is active}
        \State $(s^{\mathrm{cur}},s^{\mathrm{tar}}) \gets
        \Call{GetStates}{\mathcal I_n,h}$
        \State $\mathcal Q \gets
        \Call{GraphRetrieve}
        {\mathcal G,\mathcal I_n,s^{\mathrm{cur}},s^{\mathrm{tar}},K}$
        \State $(h,\mathcal R_n) \gets
        \Call{SelectAct}
        {\mathcal A,\mathcal I_n,h,\mathcal Q,\mathcal R_n}$
    \EndWhile

    \State $\tau_n \gets
    \Call{BuildTrajectory}{\mathcal I_n,h}$
    \State $\mathcal D \gets
    \mathcal D \cup \{(\tau_n,\mathcal R_n)\}$

    \If{$n \bmod B = 0 \;\lor\; n=N$}
        \State $\mathcal X \gets
        \Call{ExtractExperiences}{\mathcal D}$
        \State $\mathcal F \gets
        \Call{AssessExperienceUse}{\mathcal G,\mathcal D}$
        \State $(\Delta\mathcal V,\Delta\mathcal E) \gets
        \Call{PlanJointEdits}{\mathcal G,\mathcal X,\mathcal F}$
        \State $\mathcal G \gets
        \Call{ApplyJointEdits}
        {\mathcal G,\Delta\mathcal V,\Delta\mathcal E}$
        \State $\mathcal D \gets \varnothing$
    \EndIf
\EndFor

\State \Return $\mathcal G$
\end{algorithmic}
\end{algorithm}

\subsubsection{State-Grounded Experience Composition}
\label{sec:experience_composition}

By sharing semantically equivalent state nodes and consolidating redundant experience edges, the CEG provides a compact representation of stored experiences.
Experiences with equivalent entry or outcome states reuse the same nodes, while semantically equivalent transitions share an edge.
Beyond compactness, shared state nodes serve as interfaces for experience composition, connecting the outcome state of one experience to the entry state of another.

We define an experience composition as a \emph{directed path} $\mathcal C=(e_{i_1},\ldots,e_{i_L})$ consisting of $L\ge1$ experience edges in the CEG.
For $L\ge2$, consecutive edges satisfy
\begin{equation}
    \operatorname{dst}(e_{i_\ell})
    =
    \operatorname{src}(e_{i_{\ell+1}}),
    \qquad \ell=1,\ldots,L-1,
    \label{eq:experience_composition}
\end{equation}
where $\operatorname{src}$ and $\operatorname{dst}$ denote the source and target state nodes of an experience edge, respectively.
When $L=1$, the composition consists of a single experience.
This path-based representation allows the same stored experience to participate in different compositions for different tasks.

To retrieve state-grounded compositions, \textsc{GraphRetrieve} first matches the current state $s^{\mathrm{cur}}$ and target state $s^{\mathrm{tar}}$ to candidate entry and outcome nodes in the CEG.
Candidate entry nodes are grounded in the current observations and interaction history, whereas candidate outcome nodes represent the task-relevant conditions to be achieved.
It then retrieves directed paths connecting the two candidate node sets.
When no complete path is available, relevant partial paths originating from a matched entry node are retained as candidates, including single-experience paths with $L=1$.
The candidate paths are assessed for relevance to the instruction $\mathcal I$ using the retrieval keys $c_i$ of their constituent experiences, and up to $K$ candidate compositions are returned as $\mathcal Q$.
The agent $\mathcal A$ then selects the candidate most suitable for the task instruction and current context.

\subsubsection{Joint Experience Evolution}
\label{sec:experience_evolution}

We evolve the CEG through additions, revisions, and removals of state nodes and experience edges.
To distinguish changes to experiences from changes to their relations, we formulate them as edge and node edits, respectively, and jointly plan both according to their dependencies.
From trajectories collected during experience-guided execution, we extract candidate experiences $\mathcal X$.
From the corresponding experience-use records, we aggregate feedback $\mathcal F$ on the applicability, strategy adoption, and realized outcomes of stored experiences.
Together, $\mathcal X$ and $\mathcal F$ guide the joint planning of the edge and node edits

\smallskip
\noindent\textbf{Node Edits.}
Node edits $\Delta\mathcal V$ add states needed to represent new experiences or refine existing transitions, merge states with equivalent execution-relevant conditions, and revise incomplete or inaccurate state descriptions.
When a refinement applies to only a subset of the experiences incident on a state, we create or reuse a separate node for that subset instead of modifying the shared node for all connected experiences.
Each proposed node edit is considered with the affected incoming and outgoing edges, with any required endpoint or transition revisions incorporated into $\Delta\mathcal E$.

\smallskip
\noindent\textbf{Edge Edits.}
Edge edits $\Delta\mathcal E$ add new experience edges, revise the strategies and endpoint associations of existing experiences, and remove edges contradicted by execution evidence or rendered redundant.
When an experience is applied under supported entry conditions, local execution evidence is used to identify procedural flaws and incorporate observed improvements into its strategy.
Experiences with equivalent usage contexts, endpoints, and strategies are merged, whereas distinct strategies between the same pair of states remain as parallel edges.
Conversely, decomposing a transition into two consecutive experience edges introduces an intermediate state in $\Delta\mathcal V$, with a separate strategy assigned to each edge.
After joint planning, we apply $\Delta\mathcal V$ and $\Delta\mathcal E$ together so that state refinements and experience revisions remain mutually consistent, then remove redundant or isolated nodes after reconnecting the affected edges.

%% file: sec/4_experiments.tex
In our experiments, we seek to answer the following questions:
\textbf{Q1:} How does \nickname compare with general-purpose memory systems and self-evolving embodied agents?
\textbf{Q2:} How do experience composition and experience evolution each contribute to self-improvement?
\textbf{Q3:} Can \nickname continually improve on held-out tasks while maintaining a compact experience graph?

\smallskip
\textbf{Benchmarks and Metrics.}
We evaluate on EmbodiedBench~\citep{yang2025embodiedbench} and EmbodiedCLBench~\citep{huang2026embodiedclbench}.
For EmbodiedBench, we use EB-Habitat and EB-ALFRED, both of which provide high-level skill interfaces.
EB-Habitat evaluates language-conditioned navigation and rearrangement in Habitat 2.0~\citep{szot2021habitat}, while EB-ALFRED evaluates household manipulation in AI2-THOR~\citep{kolve2017ai2}.
Each environment contains 300 episodes across six categories, with 50 episodes per category.
EmbodiedCLBench evaluates compositional generalization by testing whether agents can use experience from basic household tasks to solve unseen advanced tasks that require combining previously learned skills.
It contains 168 basic tasks across six categories and 100 advanced tasks, each combining atomic actions from two to four basic-task categories.
We report held-out task success rate (SR, \%) using each benchmark's success criterion.

\smallskip
\textbf{Evaluation Protocol.}
We use Qwen3.8-27B~\citep{qwen38} as the backbone model for the base agent across all benchmarks.
All methods share the same task splits and interaction order.
Each run starts without cross-episode experience and completes a single pass through the interaction tasks.
Experience updates occur only at batch boundaries, using trajectories and feedback exclusively from the interaction stream.
Accumulated experience remains fixed throughout held-out evaluation.
For each EmbodiedBench environment, we hold out each of three 100-episode folds in turn and use the remaining 200 episodes for interaction in batches of 25.
We report final held-out SR averaged across the three folds after 200 interaction episodes per fold.
For EmbodiedCLBench, agents complete all 168 basic tasks in batches of 21, after which we report SR on the 100 held-out advanced tasks.

\smallskip
\textbf{Baselines.}
We compare against a no-experience baseline, general-purpose memory systems, skill-retrieval methods, and self-evolving embodied agents:
1) \textbf{NoExp}: The same base agent without persistent cross-episode experience.
2) \textbf{Mem0}~\citep{chhikara2025mem0}: Extracts and consolidates salient information from interactions into persistent memories for subsequent retrieval.
3) \textbf{G-Memory}~\citep{zhang2025gmemory}: Organizes insights, queries, and interaction histories into a hierarchical graph memory that supports retrieval and evolves with new experience.
4) \textbf{LangMem}~\citep{langmem2025}: Extracts, consolidates, and retrieves long-term memories to support knowledge reuse across tasks.
5) \textbf{ReasoningBank}~\citep{ouyang2025reasoningbank}: Distills transferable reasoning strategies from self-judged successful and failed trajectories and retrieves them to guide subsequent execution.
6) \textbf{ReMe}~\citep{cao2025reme}: Distills procedural experiences from trajectories, supports context-adaptive reuse, and refines the memory pool based on utility.
7) \textbf{Graph-of-Skills}~\citep{li2026graphofskills}: Organizes reusable skills in a graph and retrieves dependency-aware skill bundles for task execution.
8) \textbf{EmbodiSkill}~\citep{ju2026embodiskill}: Uses skill-aware reflection to distinguish skill defects from execution lapses and selectively revise persistent procedural skills.
9) \textbf{SHAPER}~\citep{wang2026shaper}: Evolves skills and a context-construction harness through environment feedback, with model parameters frozen.

\begin{table*}[t]
\centering
\caption{
Held-out task success rates (\%) on EmbodiedBench after 200 interaction episodes.
Results are averaged across the three held-out folds, covering 300 episodes in each environment.
Avg.\ denotes the overall success rate across the six categories.
}
\label{tab:embodiedbench}

\footnotesize
\renewcommand{\arraystretch}{1.1}

\begin{tabular*}{\textwidth}{@{\hspace{2pt}\extracolsep{\fill}}l*{14}{c}@{\hspace{2pt}}}
\toprule
\multirow{2}{*}{\textbf{Method}}
& \multicolumn{7}{c}{\textbf{EB-Habitat}}
& \multicolumn{7}{c}{\textbf{EB-ALFRED}} \\
\cmidrule(lr){2-8}
\cmidrule(lr){9-15}
& \textbf{Avg.}
& \textbf{Base}
& \textbf{Com.}
& \textbf{Comp.}
& \textbf{Vis.}
& \textbf{Spa.}
& \textbf{Long}
& \textbf{Avg.}
& \textbf{Base}
& \textbf{Com.}
& \textbf{Comp.}
& \textbf{Vis.}
& \textbf{Spa.}
& \textbf{Long} \\
\midrule

NoExp
& 60.7 & 96 & 46 & 68 & 58 & 44 & 52
& 68.7 & 78 & 70 & 78 & 58 & 52 & 76 \\

Mem0~\citep{chhikara2025mem0}
& 65.3 & \underline{98} & 56 & \underline{78} & 64 & 40 & 56
& 71.7 & 78 & 74 & \underline{80} & 58 & 62 & \underline{78} \\

G-Memory~\citep{zhang2025gmemory}
& 60.0 & 94 & 50 & \textbf{80} & 60 & 34 & 42
& 67.3 & 78 & 80 & 68 & 44 & 58 & 76 \\

LangMem~\citep{langmem2025}
& 65.3 & 96 & 52 & 72 & 66 & 46 & 60
& \underline{73.3} & \underline{82} & \underline{82} & \underline{80} & 56 & \underline{68} & 72 \\

ReasoningBank~\citep{ouyang2025reasoningbank}
& 63.7 & 96 & 60 & 74 & 58 & 38 & 56
& 69.3 & 80 & \underline{82} & 70 & 52 & 58 & 74 \\

ReMe~\citep{cao2025reme}
& \underline{66.7} & 96 & \underline{62} & 70 & 68 & 54 & 50
& 70.7 & 74 & 76 & 78 & 52 & \textbf{72} & 72 \\

Graph-of-Skills~\citep{li2026graphofskills}
& 62.3 & 92 & 46 & 70 & \underline{74} & 46 & 46
& 71.7 & \underline{82} & 72 & \underline{80} & \underline{62} & 60 & 74 \\

EmbodiSkill~\citep{ju2026embodiskill}
& 65.7 & 96 & 38 & \underline{78} & 62 & \underline{56} & \underline{64}
& 71.7 & 80 & 78 & 78 & 56 & 64 & 74 \\

SHAPER~\citep{wang2026shaper}
& 62.3 & \textbf{100} & 46 & 66 & 68 & 36 & 58
& 70.7 & 74 & \underline{82} & 78 & 56 & 64 & 70 \\

\textbf{EmbodiEvo (Ours)}
& \textbf{75.7} & \underline{98} & \textbf{66} & \textbf{80} & \textbf{80} & \textbf{60} & \textbf{70}
& \textbf{79.0} & \textbf{84} & \textbf{86} & \textbf{84} & \textbf{66} & \textbf{72} & \textbf{82} \\

\bottomrule
\end{tabular*}

\end{table*}

\begin{table}[t]
\centering
\caption{
Held-out task results on EmbodiedCLBench after 168 basic tasks,
using an 18-action budget for all methods.
Overall SR (\%) is computed over all 100 advanced tasks.
The remaining columns report successful/total tasks, grouped by
the number of distinct basic-task categories they combine.
}
\label{tab:embodiedclbench}

\footnotesize
\renewcommand{\arraystretch}{1.1}

\begin{tabular*}{\columnwidth}{@{\hspace{2pt}\extracolsep{\fill}}l*{4}{c}@{\hspace{2pt}}}
\toprule
\multirow{2}{*}{\textbf{Method}}
& \multirow{2}{*}{\textbf{Overall}}
& \multicolumn{3}{c}{\makebox[0pt][c]{\textbf{Basic-Task Categories}}} \\
\cmidrule(lr){3-5}
& & \textbf{2} & \textbf{3} & \textbf{4} \\
\midrule
NoExp
& 28.0 & 8/34 & 12/34 & 8/32 \\

Mem0~\citep{chhikara2025mem0}
& 38.0 & \underline{12/34} & 11/34 & \underline{15/32} \\

G-Memory~\citep{zhang2025gmemory}
& 35.0 & 10/34 & 12/34 & 13/32 \\

LangMem~\citep{langmem2025}
& 38.0 & 11/34 & \underline{14/34} & 13/32 \\

ReasoningBank~\citep{ouyang2025reasoningbank}
& 27.0 & 8/34 & 10/34 & 9/32 \\

ReMe~\citep{cao2025reme}
& 35.0 & 11/34 & 12/34 & 12/32 \\

Graph-of-Skills~\citep{li2026graphofskills}
& \underline{41.0} & \underline{12/34} & \underline{14/34} & \underline{15/32} \\

EmbodiSkill~\citep{ju2026embodiskill}
& 34.0 & 11/34 & 11/34 & 12/32 \\

SHAPER~\citep{wang2026shaper}
& 28.0 & 6/34 & 9/34 & 13/32 \\

\textbf{EmbodiEvo (Ours)}
& \textbf{51.0} & \textbf{14/34} & \textbf{18/34} & \textbf{19/32} \\
\bottomrule
\end{tabular*}

\end{table}

\subsection{Main Results}
\label{sec:results}

\noindent\textbf{Evaluation on EmbodiedBench.}
As shown in \cref{tab:embodiedbench}, \nickname achieves success rates of 75.7\% on EB-Habitat and 79.0\% on EB-ALFRED, outperforming the strongest baselines, ReMe and LangMem, by 9.0\% and 5.7\%, respectively.
Among the baselines, G-Memory falls below NoExp, suggesting that graph-based memory organization alone does not guarantee effective experience reuse.
Graph-of-Skills provides dependency-aware retrieval, while EmbodiSkill and SHAPER revise skills and execution context, but these mechanisms alone do not ensure that relations among experiences remain appropriate as the experiences evolve.
\nickname addresses this limitation through coordinated evolution in the CEG, jointly updating experiences and their relations to keep related experiences compatible as experiences change.
\nickname also performs strongly on Complex and Long-Horizon tasks, supporting the value of state-grounded composition in combining experiences along task-relevant graph paths according to the current execution state to guide multi-stage execution.

\begin{figure*}[t]
\centering
\centerline{
\includegraphics[width=\textwidth]{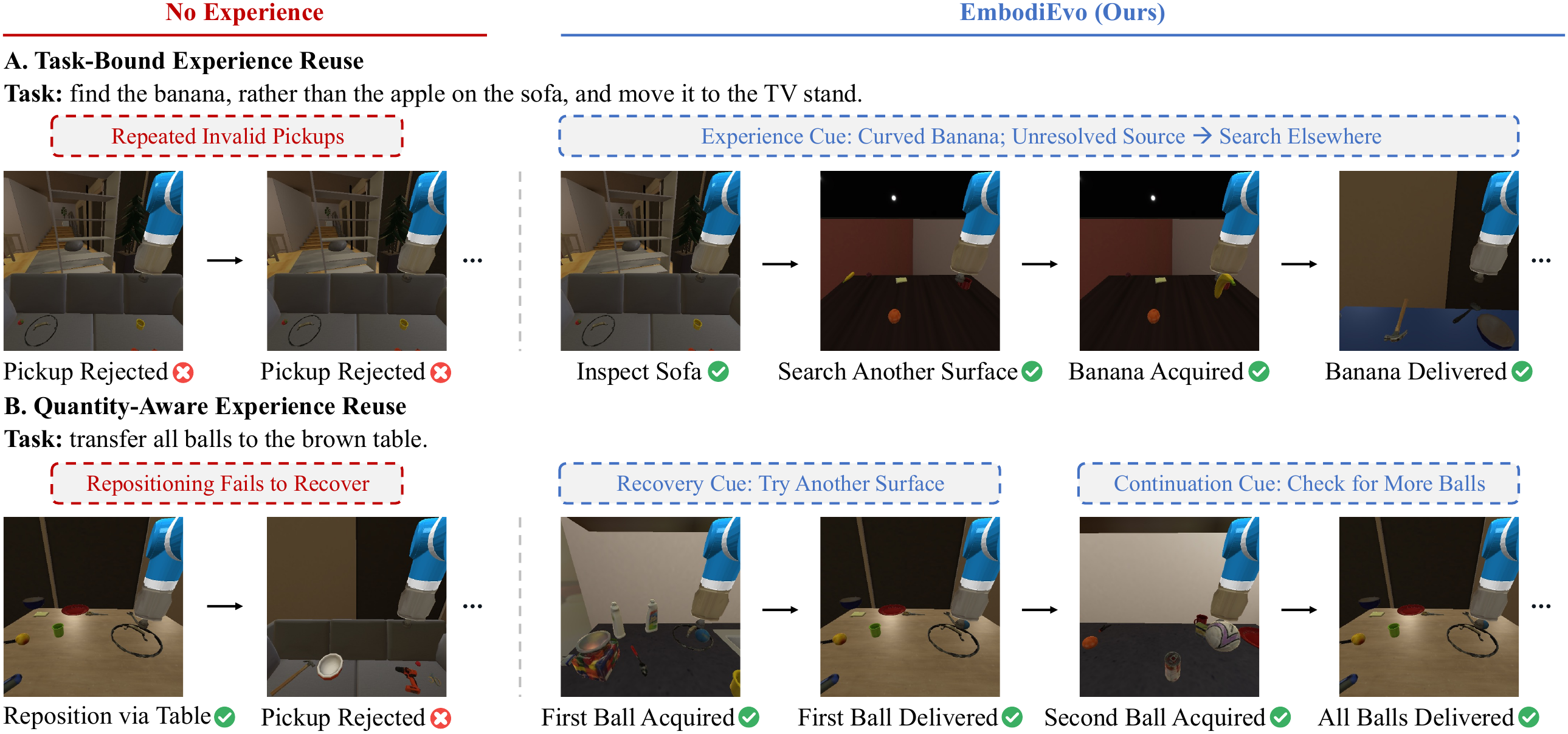}
}
\caption{
Qualitative Comparison on EmbodiedBench. 
A. \nickname uses experience to find and deliver the banana, while NoExp repeats failed pickups. 
B. \nickname searches new surfaces and delivers both balls, while NoExp’s pickup still fails after repositioning.
}
\label{fig:qualitative_eb}
\end{figure*}

\cref{fig:qualitative_eb} illustrates how experience guides recovery and task completion.
In \cref{fig:qualitative_eb}.A, NoExp repeats failed pickup attempts near the sofa, whereas \nickname searches another surface, finds the banana, and delivers it to the TV stand.
In \cref{fig:qualitative_eb}.B, NoExp's pickup still fails after repositioning, while \nickname delivers the first ball, checks for additional balls, and continues until both are transferred to the brown table.
These examples demonstrate how experience helps adapt execution to the current situation.

\begin{table}[t]
\centering
\caption{
Ablations on EB-Habitat using Qwen3.8-27B.
Results are averaged across the three held-out folds.
Avg.\ denotes the overall success rate (\%) over all 300 held-out episodes.
}
\label{tab:ablation_ebhab}
\footnotesize
\setlength{\tabcolsep}{2pt}
\renewcommand{\arraystretch}{1.1}

\begin{tabular*}{\columnwidth}{
    @{\hspace{2pt}\extracolsep{\fill}}l*{7}{c}@{\hspace{2pt}}
}
\toprule
\multirow{2}{*}{\textbf{Ablation}}
& \multirow{2}{*}{\textbf{Avg.}}
& \multicolumn{6}{c}{\textbf{EB-Habitat}} \\
\cmidrule(lr){3-8}
& & \textbf{Base} & \textbf{Com.} & \textbf{Comp.}
  & \textbf{Vis.} & \textbf{Spa.} & \textbf{Long} \\
\midrule

NoExp
& 60.7 & 96 & 46 & 68 & 58 & 44 & 52 \\

\midrule
\multicolumn{8}{@{\hspace{2pt}}l}{
    \textit{Experience Retrieval}
} \\
Edge Retrieval
& 72.0 & \textbf{98} & 64 & 72 & 76 & \textbf{62} & 60 \\
\textbf{Path Retrieval (Ours)}
& \textbf{75.7} & \textbf{98} & \textbf{66}
& \textbf{80} & \textbf{80} & 60 & \textbf{70} \\

\midrule
\multicolumn{8}{@{\hspace{2pt}}l}{
    \textit{Experience Evolution}
} \\
Append Only
& 68.3 & 94 & 60 & 68 & 70 & 58 & 60 \\
Node Edits Only
& 69.7 & 94 & 60 & 70 & 76 & 56 & 62 \\
Edge Edits Only
& 71.0 & 96 & 64 & 72 & 76 & 56 & 62 \\
Independent Edits
& 72.7 & \textbf{98} & \textbf{66} & 76 & 74 & 58 & 64 \\
w/o Usage Feedback
& 71.3 & 96 & 56 & 78 & 76 & \textbf{60} & 62 \\
\textbf{Joint Edits (Ours)}
& \textbf{75.7} & \textbf{98} & \textbf{66}
& \textbf{80} & \textbf{80} & \textbf{60} & \textbf{70} \\

\bottomrule
\end{tabular*}

\end{table}

\begin{figure*}[t]
\centering
\centerline{
\includegraphics[width=\textwidth]{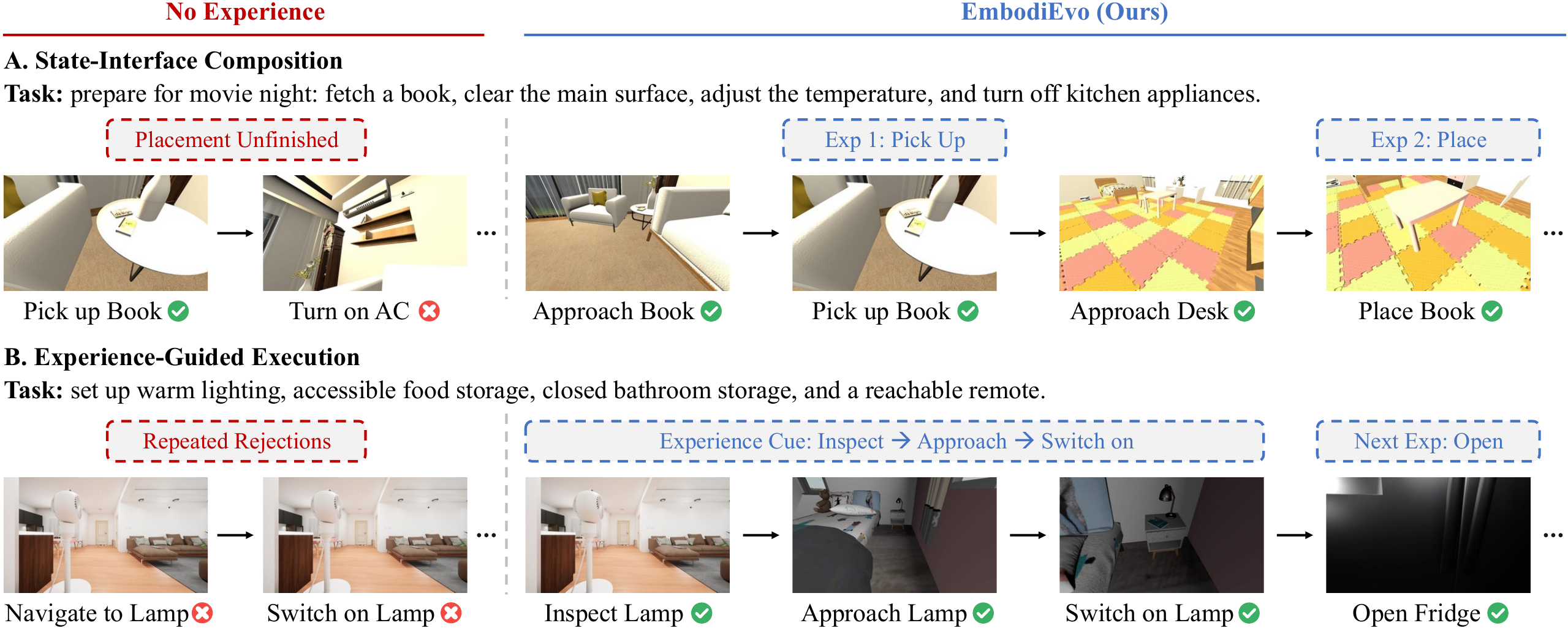}
}
\caption{
Qualitative Comparison on EmbodiedCLBench. 
A. \nickname combines pickup and placement experiences, while NoExp leaves the book unplaced.
B. Experience guides \nickname to switch on the lamp, while NoExp’s attempts fail.
}
\label{fig:qualitative_cl}
\end{figure*}

\begin{figure*}[t]
\centering
\centerline{
\includegraphics[width=\textwidth]{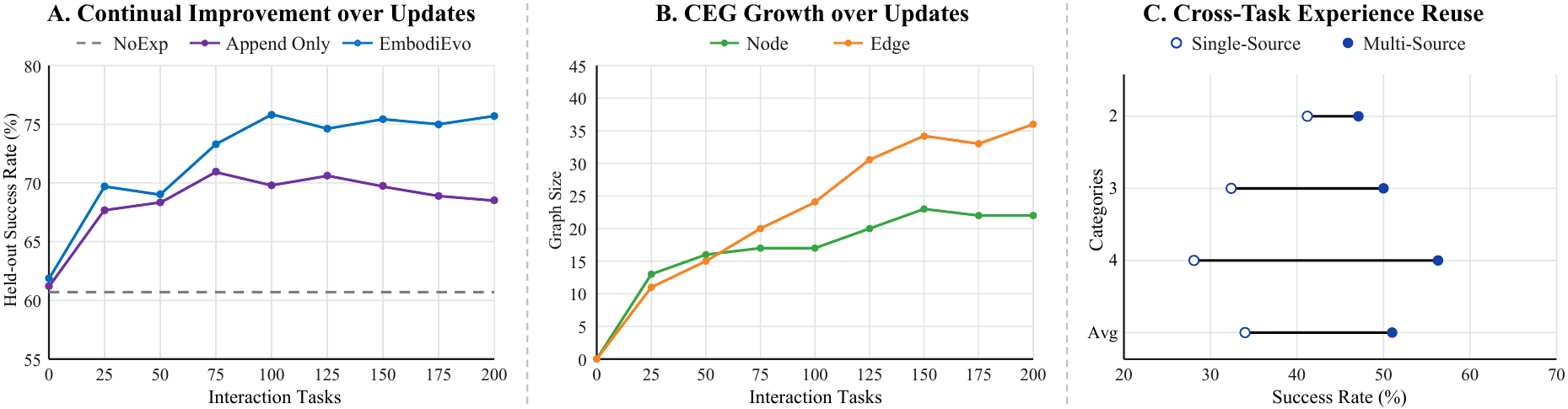}
}
\caption{
Additional Analysis of \nickname. 
A. Held-out success rates over CEG updates.
B. Growth of state nodes and experience edges during CEG evolution.
C. Success rates of cross-task experience reuse across tasks involving different numbers of categories.
}
\label{fig:analysis}
\end{figure*}

\smallskip
\noindent\textbf{Evaluation on EmbodiedCLBench.}
As shown in \cref{tab:embodiedclbench}, after accumulating experience from 168 basic tasks, \nickname achieves a success rate of 51.0\% on held-out advanced tasks, exceeding Graph-of-Skills and NoExp by 10.0\% and 23.0\%, respectively.
Graph-of-Skills becomes the strongest baseline, suggesting that dependency-aware skill reuse is particularly useful when advanced tasks require new combinations of previously learned behaviors.
Meanwhile, EmbodiSkill and SHAPER achieve 34.0\% and 28.0\%, indicating that updates from basic-task feedback do not automatically translate into effective reuse under new goal combinations.
\nickname addresses this transfer challenge through coordinated evolution in the CEG: feedback refines both experiences and their relations that govern how experiences can be composed in subsequent tasks.
On tasks combining three and four basic-task categories, \nickname outperforms the strongest baselines by 11.8\% and 12.5\%, respectively.
These gains support the value of state-grounded composition in reusing experiences across multiple tasks and guiding the transitions between them.

\cref{fig:qualitative_cl} illustrates this reuse during advanced-task execution.
In \cref{fig:qualitative_cl}.A, \nickname combines pickup and placement experiences to move the book to the desk, while NoExp leaves it unplaced before attempting another subgoal.
In panel~B, \nickname follows an experience-guided sequence of inspecting, approaching, and switching on the lamp before proceeding to open the fridge, whereas NoExp's attempts to reach and switch on the lamp are instead rejected.
Together, these examples illustrate how accumulated experience supports both the completion of individual subgoals and progression to subsequent ones.

\subsection{Ablation Study}
\label{sec:ablation}

\noindent\textbf{Experience Retrieval.}
To evaluate state-grounded experience composition, we compare Edge Retrieval, which selects individually relevant experience edges, with Path Retrieval, which composes experiences along state-connected paths for successive execution.
Path Retrieval improves overall SR from 72.0\% to 75.7\%, with gains of 8\% and 10\% on Complex and Long-Horizon tasks, respectively.
These gains suggest that shared states provide effective links for composing experiences, allowing retrieved experiences to guide multiple stages of execution.

\smallskip
\noindent\textbf{Evolution Operations.}
To examine which graph elements benefit from revision, we compare four variants.
Append Only adds new experience without revising the existing graph. Node Edits Only and Edge Edits Only restrict revisions to state nodes and experience edges, respectively. Independent Edits permits both types of edits but plans them independently.
Independent Edits achieves 72.7\% SR, outperforming Append Only (68.3\%), Node Edits Only (69.7\%), and Edge Edits Only (71.0\%).
These results highlight the complementary benefits of refining shared state abstractions and the experience transitions defined over them, beyond simply accumulating new experience.

\smallskip
\noindent\textbf{Evolution Mechanisms.}
We further examine how revisions are coordinated and what feedback informs them.
Unlike Independent Edits, Joint Edits coordinates node and edge revisions according to their dependencies.
The w/o Usage Feedback variant retains trajectories and joint editing but removes experience-use records of applicability, adoption, and execution outcomes.
Joint Edits improves overall SR from 72.7\% to 75.7\%, while removing usage feedback reduces it to 71.3\%, with the largest drops on Common and Long-Horizon tasks (10\% and 8\%, respectively).
These results support accounting for dependencies between shared states and their associated transitions during evolution, while highlighting the value of experience-specific usage feedback in guiding targeted graph revisions.

\subsection{Additional Analysis}
\label{sec:analysis}

\noindent\textbf{Continual Improvement over Updates.}
To evaluate continual improvement, we track held-out performance over CEG updates.
As shown in \cref{fig:analysis}.A, \nickname improves from 60.7\% to 75.7\%, with most gains achieved within the first 100 interactions and performance subsequently stabilizing around 75\%.
Append Only also improves initially, but peaks at approximately 71\% before declining overall to 68.3\%, while NoExp remains at 60.7\%.
This comparison suggests that experience accumulation offers initial benefits, whereas our update mechanism yields larger gains that persist over subsequent interactions, highlighting the effectiveness of CEG evolution.

\smallskip
\noindent\textbf{CEG Growth over Updates.}
To characterize CEG growth, we track the numbers of state nodes and experience edges.
\cref{fig:analysis}.B shows that both counts increase gradually overall, reaching 22 nodes and 36 edges after 200 interaction tasks.
Node growth slows in the later stages, while the edge count continues to rise modestly.
Occasional decreases in both counts further indicate that updates also revise the existing experience structure.
Together, these trends suggest that our update mechanism incorporates new experiences while maintaining a relatively compact graph.

\smallskip
\noindent\textbf{Cross-Task Experience Reuse.}
To evaluate cross-task experience reuse, we compare single-source and multi-source reuse on tasks spanning different numbers of categories.
As shown in \cref{fig:analysis}.C, multi-source reuse improves overall success from 34\% to 51\%, with gains of 6\%, 18\%, and 28\% on two-, three-, and four-category tasks, respectively.
The widening gap suggests that combining experiences becomes increasingly valuable as task requirements span more categories.
These results support the CEG's ability to compose experiences acquired from different tasks and reuse them to address new tasks.

%% file: sec/5_conclusion.tex
In this paper, we propose \textbf{\nickname}, a framework for continual self-improvement of embodied agents through experience-guided execution and feedback-driven evolution. 
At its core is a \emph{Compositional Experience Graph}, which represents experiences as state-transition edges and their relations through shared state nodes.
\nickname composes experiences through state-grounded paths and jointly evolves state nodes and experience edges based on execution feedback.
Experiments on multiple benchmarks demonstrate its effectiveness in continually improving held-out task success.
These results highlight the importance of updating both experiences and their relations for the continual self-improvement of embodied agents.

%% file: sec/6_appendix.tex
\section{Evaluation Details}
\label{sec:supp_evaluation}

\subsection{Benchmarks and Task Settings}
\label{sec:supp_benchmarks}

\noindent\textbf{EmbodiedBench.}
For both EB-Habitat and EB-ALFRED, the columns Base, Com., Comp., Vis., Spa., and Long correspond to the Base, Common Sense, Complex Instruction, Visual Appearance, Spatial Awareness, and Long Horizon subsets, respectively~\citep{yang2025embodiedbench}.
Following the benchmark setting, we allow up to 30 environment actions per episode in both environments, with the same budget applied to all methods.

\smallskip
\noindent\textbf{EmbodiedCLBench.}
Basic and Advanced tasks have shortest-path lengths of 6 and 12 steps, respectively, where each step corresponds to one action selection~\citep{huang2026embodiedclbench}.
We allow up to 12 steps per Basic task during experience accumulation.
For Advanced-task evaluation, our main-paper results use an \textbf{18-step} budget for all methods.
The original benchmark uses a 15-step evaluation budget, allowing three extra steps beyond the shortest path.
We additionally report results under this original budget in \cref{sec:supp_action_budget}.

\subsection{Evaluation Protocol}
\label{sec:supp_protocol}

\noindent\textbf{EmbodiedBench.}
For each environment, we partition the 300 episodes into three category-balanced folds of 100 episodes, with 16--17 episodes from each capability subset per fold.
Episodes sharing a normalized instruction or an underlying task instance are assigned to the same fold.
Underlying task instances are identified by original trajectory identifiers in EB-ALFRED and by the pair of scene ID and original episode ID in EB-Habitat.
For EB-Habitat, episodes with identical initial states and goals are also grouped together.
Each fold is held out in turn, while the remaining 200 episodes are used for experience accumulation.
Each run starts without experience accumulated from prior task interactions.

\smallskip
\noindent\textbf{EmbodiedCLBench.}
We retain the benchmark's Basic/Advanced task division, using the full set of 168 Basic tasks for experience accumulation and the 100 Advanced tasks for held-out evaluation.
Basic tasks contain two atomic actions each, while Advanced tasks combine four atomic actions spanning two to four Basic-task categories.
The two sets have disjoint task IDs and share scenes and some atomic actions, allowing us to evaluate transfer to new task compositions.

\smallskip
\noindent
Across all benchmarks, methods use the same task splits and interaction order.
Experience remains fixed during held-out evaluation, and held-out trajectories and feedback are excluded from subsequent experience updates.

\smallskip
\noindent\textbf{Evaluation Checkpoints.}
For the main results, we report held-out performance after completing all interaction tasks.
To assess continual improvement through experience evolution, we additionally evaluate EB-Habitat at five checkpoints: 0, 50, 100, 150, and 200 interaction episodes.
At each checkpoint, SR is averaged across the three held-out folds.
These checkpoint results are provided in \cref{sec:supp_continual_improvement}.

\section{Implementation Details}
\label{sec:supp_implementation}

\subsection{Implementation of \nickname}
\label{sec:supp_method_implementation}

\noindent\textbf{Models.}
Across all benchmarks, we use Qwen3.8-27B~\citep{qwen38} for task execution,
experience extraction, experience selection, and graph updating.
Model parameters remain fixed throughout interaction and evaluation.

\smallskip
\noindent\textbf{Experience Construction.}
Qwen3.8-27B extracts reusable decisions from interaction trajectories
and RGB observations, grounds them to evidence-supported state
endpoints, and reviews the resulting candidates before graph insertion.

\smallskip
\noindent\textbf{Experience Retrieval.}
We use \texttt{all-MiniLM-L6-v2} for similarity scoring during retrieval~\citep{reimers2019sentencebert, wang2020minilm}.
At each planning call, the task instruction, current state, and target
state guide the retrieval of up to five candidate experience
compositions.
The selector then provides up to two experiences from these candidates
to the execution agent.

\smallskip
\noindent\textbf{Experience Updates.}
The CEG remains fixed while the agent completes an interaction batch.
After the batch, the graph updater receives the collected trajectories,
extracted candidate experiences, and experience-use feedback.
It assesses applicability, strategy adoption, and observed outcomes
when jointly planning node and edge edits.
The proposed edits are compiled and checked for consistency before
being jointly applied to the CEG.
The updated graph is used in the next batch.
The execution and evolution prompts are provided in
\cref{sec:prompt_examples}.

\subsection{Baseline Adaptation}
\label{sec:supp_baseline_adaptation}

All baselines use the same execution backbone and benchmark interfaces.
Each experience-based baseline collects its own interaction trajectories
and follows the batch-update and held-out evaluation protocol in
\cref{sec:supp_protocol}.
The retrieval-based baselines construct experience context at the
first planning call and reuse it throughout the episode.

\smallskip
\noindent\textbf{NoExp.}
The planner uses the task instruction, observations, and interaction
history of the current episode, without retaining cross-episode
experience.

\smallskip
\noindent\textbf{Mem0}~\citep{chhikara2025mem0}.
We adapt the original implementation with a procedural-memory
extraction prompt that converts successful and failed trajectories
into task cues, outcomes, procedures, and warnings.
Retrieval returns up to five memories by embedding similarity,
with a threshold of 0.1.

\smallskip
\noindent\textbf{G-Memory}~\citep{zhang2025gmemory}.
We retain the query, interaction, and insight hierarchy, mapping
interaction records and insight projection to a single embodied actor.
Retrieval supplies up to two successful cases, one failed case,
and ten insights, with a similarity threshold of 0.3 for case retrieval.

\smallskip
\noindent\textbf{LangMem}~\citep{langmem2025}.
We use the original memory manager with an embodied-task schema
and separate stores for successful and failed experience.
Successful records support insertion and revision, while failure
records retain warnings and outcome evidence without procedure content.
Retrieval merges results from both stores and returns up to five
records with a similarity threshold of 0.1.
For the EmbodiedCLBench main results, each record contains at most
eight procedure steps and four warnings, and vector retrieval
indexes only task cues.

\smallskip
\noindent\textbf{ReasoningBank}~\citep{ouyang2025reasoningbank}.
We use a local implementation with success and failure extraction
prompts adapted from the original implementation, following the
single-rollout setting without MaTTS.
Each trajectory contributes up to three reasoning entries;
retrieval returns the entries associated with the most similar
prior task.

\smallskip
\noindent\textbf{ReMe}~\citep{cao2025reme}.
We adapt the original task-memory workflow, retaining extraction
from successful and failed trajectories, comparative analysis,
validation, and deduplication.
The planner retrieves up to five experiences by vector similarity.
Updates process collected trajectories without additional
environment rollouts.

\smallskip
\noindent\textbf{Graph-of-Skills}~\citep{li2026graphofskills}.
We retain the original graph retriever and initialize an empty
skill library.
Up to four skills are extracted from each interaction trajectory,
deduplicated, and added incrementally together with their graph relations.
The planner receives the ranked skills and relations returned
by the retriever.

\smallskip
\noindent\textbf{EmbodiSkill}~\citep{ju2026embodiskill}.
We retain the original skill manual and reflection mechanism.
All reflections within a batch refer to the same manual version
and are consolidated into one revision at the batch boundary.
The planner receives the complete current manual.

\smallskip
\noindent\textbf{SHAPER}~\citep{wang2026shaper}.
Our online adaptation reuses SHAPER's diagnostic prompts and
harness validator.
We initialize the skill with a fixed generic instruction to follow
the benchmark action interface and output format and to ground
decisions in observations and action feedback.
The initial harness returns an empty context.
The textual skill is updated during the first four interaction batches,
then fixed while the Python context harness is updated during
the remaining four.
At each planning call, the planner receives the current skill
and context generated by the harness from the current episode's
agent-visible history.
Harness candidates undergo code validation and checks on synthetic
histories, without additional validation rollouts.

\subsection{Ablation Settings}
\label{sec:supp_ablation_settings}

All evolution variants in \cref{tab:ablation_ebhab} allow
new experiences to be added.
Their edit restrictions concern maintenance of the existing graph.

\smallskip
\noindent\textbf{Restricted Edits.}
Append Only adds new experiences without revising the existing graph.
Node Edits Only permits state revisions and the required endpoint
remapping, while preserving existing experience policies and
disabling edge deletion and merging.
Edge Edits Only permits edge revision, merging, and deletion
while preserving the existing source and target state interfaces.

\smallskip
\noindent\textbf{Independent Edits.}
Node and edge proposals are generated from the same graph snapshot
without access to each other's proposals.
Both planners receive trajectory evidence and new experience candidates.
The node planner excludes incident-edge content and usage feedback,
whereas the edge planner accesses the target experience and its
associated usage records.
The proposals are subsequently combined and checked for conflicts
before application, including any required endpoint remapping.

\smallskip
\noindent\textbf{Joint Edits.}
Unlike Independent Edits, Joint Edits plans node and edge revisions
while accounting for their dependencies.
The resulting edits are applied together to maintain consistency
between shared states and their associated experiences.

\smallskip
\noindent\textbf{Removing Usage Feedback.}
The variant without usage feedback omits experience-use records
while retaining interaction trajectories, visual observations,
and newly extracted experience candidates.

\begin{figure*}[t]
\centering
\includegraphics[width=0.8\textwidth]{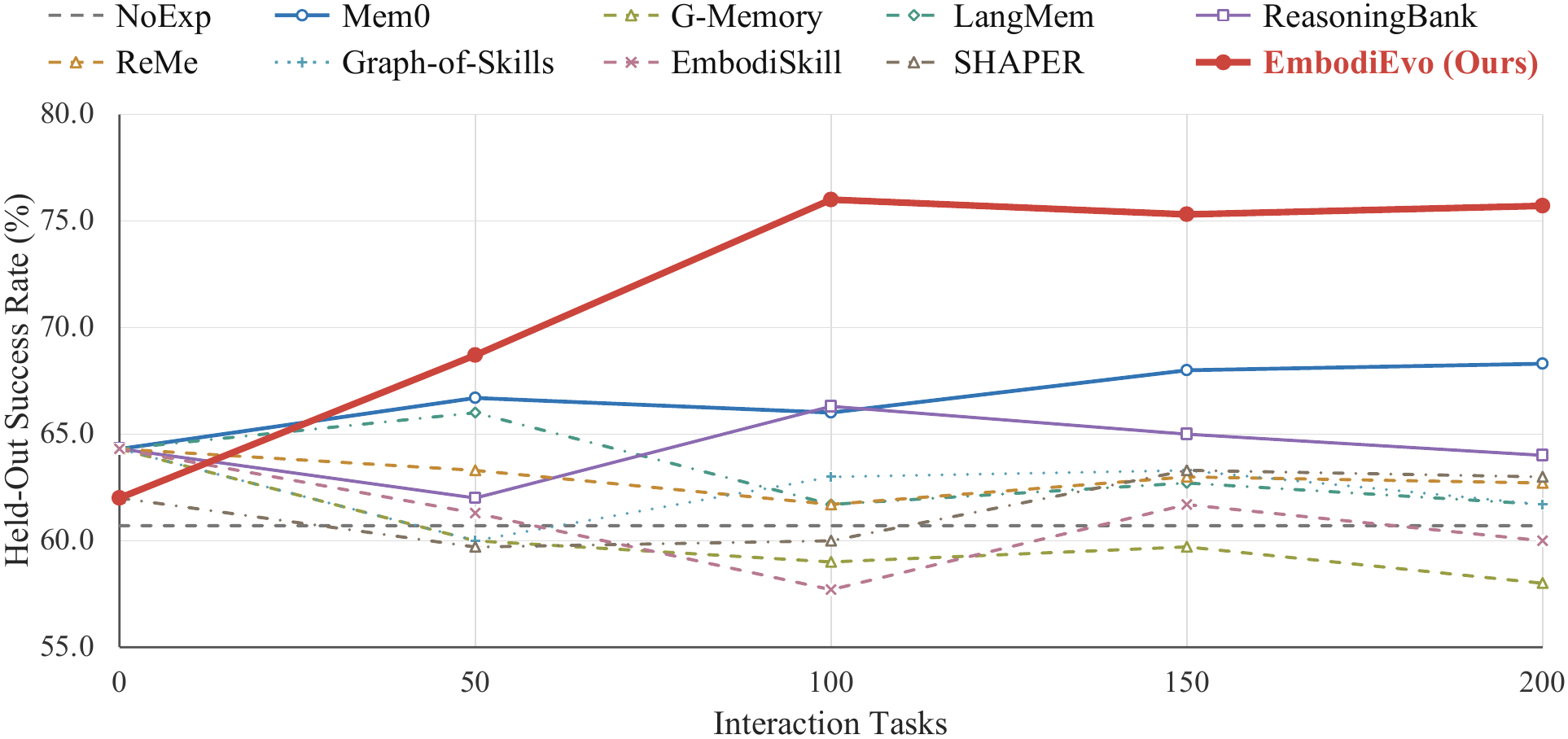}
\caption{
Continual Improvement on EB-Habitat.
\nickname improves from 62.0\% to 75.7\% and outperforms all baselines at every checkpoint after initialization.
Most gains occur within the first 100 interactions, with success rates remaining above 75\% thereafter.
The curves correspond to \cref{tab:supp_continual_improvement} and come from an additional experiment conducted separately from the runs reported in \cref{tab:embodiedbench}.
}
\label{fig:supp_continual_improvement}
\end{figure*}

\begin{table*}[t]
\centering
\caption{
Fold-Wise Results under the Grouped Three-Fold Evaluation Protocol.
We report the number of successful episodes on EmbodiedBench.
Each fold contains 100 evaluation episodes, and Overall denotes the total number of successful episodes across the three folds.
}
\label{tab:supp_fold_wise}

\footnotesize
\renewcommand{\arraystretch}{1.1}

\setlength{\tabcolsep}{4pt}
\begin{tabular*}{\textwidth}
{@{\hspace{0.5em}\extracolsep{\fill}}lcccccccc@{\hspace{0.5em}}}
\toprule
& \multicolumn{4}{c}{\textbf{EB-Habitat}}
& \multicolumn{4}{c}{\textbf{EB-ALFRED}} \\
\cmidrule(lr){2-5}
\cmidrule(lr){6-9}
\textbf{Method}
& Fold 1 & Fold 2 & Fold 3 & \textbf{Overall}
& Fold 1 & Fold 2 & Fold 3 & \textbf{Overall} \\
\midrule
\textit{Eval. episodes}
& 100 & 100 & 100 & 300
& 100 & 100 & 100 & 300 \\
\midrule
NoExp
& 63 & 62 & 57 & 182
& 65 & 75 & 66 & 206 \\

Mem0
& 66 & 70 & 60 & 196
& 67 & 84 & 64 & 215 \\

G-Memory
& 63 & 58 & 59 & 180
& 67 & 70 & 65 & 202 \\

LangMem
& 64 & 69 & 63 & 196
& 65 & 81 & 74 & 220 \\

ReasoningBank
& 66 & 68 & 57 & 191
& 69 & 72 & 67 & 208 \\

ReMe
& 73 & 69 & 58 & 200
& 66 & 74 & 72 & 212 \\

Graph-of-Skills
& 65 & 62 & 60 & 187
& 62 & 78 & 75 & 215 \\

EmbodiSkill
& 62 & 69 & 66 & 197
& 64 & 79 & 72 & 215 \\

SHAPER
& 65 & 64 & 58 & 187
& 64 & 74 & 74 & 212 \\

\textbf{\nickname (Ours)}
& \textbf{73} & \textbf{81} & \textbf{73} & \textbf{227}
& \textbf{76} & \textbf{85} & \textbf{76} & \textbf{237} \\
\bottomrule
\end{tabular*}
\end{table*}

\begin{table}[t]
\centering
\caption{
Held-out success rates (\%) on EB-Habitat after different numbers of interaction episodes.
}
\label{tab:supp_continual_improvement}

\footnotesize
\renewcommand{\arraystretch}{1.1}

\begin{tabular*}{\columnwidth}{@{\hspace{2pt}\extracolsep{\fill}}l*{5}{c}@{\hspace{2pt}}}
\toprule
\multirow{2}{*}{\textbf{Method}}
& \multicolumn{5}{c}{\makebox[0pt][c]{\textbf{Interaction Episodes}}} \\
\cmidrule(lr){2-6}
& \textbf{0} & \textbf{50} & \textbf{100} & \textbf{150} & \textbf{200} \\
\midrule

NoExp
& 60.7 & 60.7 & 60.7 & 60.7 & 60.7 \\

Mem0~\citep{chhikara2025mem0}
& 64.3 & \underline{66.7} & 66.0 & \underline{68.0} & \underline{68.3} \\

G-Memory~\citep{zhang2025gmemory}
& 64.3 & 60.0 & 59.0 & 59.7 & 58.0 \\

LangMem~\citep{langmem2025}
& 64.3 & 66.0 & 61.7 & 62.7 & 61.7 \\

ReasoningBank~\citep{ouyang2025reasoningbank}
& 64.3 & 62.0 & \underline{66.3} & 65.0 & 64.0 \\

ReMe~\citep{cao2025reme}
& 64.3 & 63.3 & 61.7 & 63.0 & 62.7 \\

Graph-of-Skills~\citep{li2026graphofskills}
& 64.3 & 60.0 & 63.0 & 63.3 & 61.7 \\

EmbodiSkill~\citep{ju2026embodiskill}
& 64.3 & 61.3 & 57.7 & 61.7 & 60.0 \\

SHAPER~\citep{wang2026shaper}
& 62.0 & 59.7 & 60.0 & 63.3 & 63.0 \\

\textbf{EmbodiEvo (Ours)}
& 62.0 & \textbf{68.7} & \textbf{76.0} & \textbf{75.3} & \textbf{75.7} \\
\bottomrule
\end{tabular*}

\end{table}

\begin{table}[t]
\centering
\caption{
Held-out task results on EmbodiedCLBench after 168 basic tasks.
We score the same rollouts as in \cref{tab:embodiedclbench} and
count a task as successful only if it is completed within 15 actions.
Overall SR (\%) is computed over all 100 advanced tasks.
The remaining columns report successful/total tasks, grouped by
the number of distinct basic-task categories they combine.
}
\label{tab:embodiedclbench_15steps}

\footnotesize
\renewcommand{\arraystretch}{1.1}

\begin{tabular*}{\columnwidth}{@{\hspace{2pt}\extracolsep{\fill}}l*{4}{c}@{\hspace{2pt}}}
\toprule
\multirow{2}{*}{\textbf{Method}}
& \multirow{2}{*}{\textbf{Overall}}
& \multicolumn{3}{c}{\makebox[0pt][c]{\textbf{Basic-Task Categories}}} \\
\cmidrule(lr){3-5}
& & \textbf{2} & \textbf{3} & \textbf{4} \\
\midrule
NoExp
& 5.0 & 2/34 & 3/34 & 0/32 \\

Mem0~\citep{chhikara2025mem0}
& 8.0 & 3/34 & 4/34 & 1/32 \\

G-Memory~\citep{zhang2025gmemory}
& 16.0 & 6/34 & \underline{8/34} & 2/32 \\

LangMem~\citep{langmem2025}
& \underline{24.0} & \underline{9/34} & \underline{8/34} & \underline{7/32} \\

ReasoningBank~\citep{ouyang2025reasoningbank}
& 12.0 & 6/34 & 5/34 & 1/32 \\

ReMe~\citep{cao2025reme}
& 14.0 & 5/34 & \underline{8/34} & 1/32 \\

Graph-of-Skills~\citep{li2026graphofskills}
& 8.0 & 2/34 & 2/34 & 4/32 \\

EmbodiSkill~\citep{ju2026embodiskill}
& 8.0 & 3/34 & 4/34 & 1/32 \\

SHAPER~\citep{wang2026shaper}
& 4.0 & 2/34 & 2/34 & 0/32 \\

\textbf{EmbodiEvo (Ours)}
& \textbf{34.0} & \textbf{11/34} & \textbf{12/34} & \textbf{11/32} \\
\bottomrule
\end{tabular*}

\end{table}

\begin{table*}[t]
\centering
\caption{
Cross-Scene and Cross-Task Transfer on EB-ALFRED.
Results are reported as task success rates (\%) over 300 episodes per evaluation protocol.
}
\label{tab:supp_disjoint_transfer}

\footnotesize
\renewcommand{\arraystretch}{1.1}

\begin{tabular*}{0.5\textwidth}
{@{\hspace{0.5em}\extracolsep{\fill}}lcc@{\hspace{0.5em}}}
\toprule
\textbf{Method} &
\textbf{Scene-disjoint} &
\textbf{Task-template-disjoint} \\
\midrule
NoExp
& 68.7 & 68.7 \\
LangMem
& 72.3 & 71.0 \\
EmbodiSkill
& 71.3 & 72.7 \\
\textbf{\nickname (Ours)}
& \textbf{77.0} & \textbf{78.7} \\
\bottomrule
\end{tabular*}
\end{table*}

\begin{table*}[t]
\centering
\caption{
Variability across three random seeds on EB-Habitat using Qwen3.8-27B.
Results are reported as task success rates (\%), with the mean and sample standard deviation computed across three runs.
}
\label{tab:supp_variability}

\footnotesize
\renewcommand{\arraystretch}{1.1}

\begin{tabular*}{0.72\textwidth}
{@{\hspace{0.5em}\extracolsep{\fill}}lcccc@{\hspace{0.5em}}}
\toprule
\textbf{Method} &
\textbf{Seed 101} &
\textbf{Seed 102} &
\textbf{Seed 103} &
\textbf{Mean $\pm$ SD} \\
\midrule
NoExp
& 60.67 & 61.67 & 58.33 & 60.22 $\pm$ 1.71 \\
\textbf{\nickname (Ours)}
& \textbf{74.67} & \textbf{77.33} & \textbf{76.33}
& \textbf{76.11 $\pm$ 1.35} \\
\bottomrule
\end{tabular*}
\end{table*}

\begin{table*}[t]
\centering
\caption{
Online Efficiency on EB-Habitat using Qwen3.8-27B.
The Empty Bank variant retains the full online execution pipeline but uses an empty experience bank.
Except for SR, all metrics are per-episode averages over 300 held-out episodes, including failures.
Model calls include all online logical invocations, retries, and cache hits.
Offline experience construction is excluded.
}
\label{tab:supp_efficiency}

\footnotesize
\renewcommand{\arraystretch}{1.1}

\begin{tabular*}{0.6\textwidth}
{@{\hspace{0.5em}\extracolsep{\fill}}lccc@{\hspace{0.5em}}}
\toprule
\textbf{Method} &
\textbf{SR (\%) $\uparrow$} &
\textbf{Env. Steps} &
\textbf{Model Calls} \\
\midrule
NoExp
& 60.7 & 14.11 & 7.39 \\

\nickname (Empty Bank)
& 61.0 & 13.60 & 13.74 \\

\textbf{\nickname (Ours)}
& \textbf{75.7} & \textbf{13.22} & \textbf{12.04} \\
\bottomrule
\end{tabular*}
\end{table*}

\begin{table}[t]
\centering
\caption{
CEG Evolution Statistics on EB-Habitat.
}
\label{tab:supp_ceg_evolution}

\footnotesize
\renewcommand{\arraystretch}{1.1}

\begin{tabular}{lc}
\toprule
\textbf{Evolution Statistics} & \textbf{Count} \\
\midrule
Added Nodes & 34 \\
Removed Nodes & 12 \\
Added Edges & 36 \\
Revised Edges & 94 \\
\bottomrule
\end{tabular}
\end{table}

\section{Additional Experimental Results}
\label{sec:supp_experiments}

\subsection{Detailed Quantitative Results}
\label{sec:supp_detailed_quantitative}

\cref{tab:supp_fold_wise} reports fold-wise results on EB-Habitat and EB-ALFRED under the grouped three-fold evaluation protocol.
Each fold contains 100 episodes, with experience banks constructed from the other two folds and frozen during evaluation.
Each episode is evaluated exactly once.

\nickname achieves the highest overall success counts on both benchmarks, with 227/300 on EB-Habitat and 237/300 on EB-ALFRED.
Compared with the strongest baselines in terms of overall performance (ReMe on EB-Habitat and LangMem on EB-ALFRED), \nickname achieves 27 and 17 additional successful episodes, respectively.
Notably, \nickname consistently improves over NoExp across all folds, with gains of 10\%, 19\%, and 16\% on EB-Habitat, and 11\%, 10\%, and 10\% on EB-ALFRED.
The consistent improvements across folds indicate that the gains are not driven by a particular favorable data split, but are maintained across different evaluation folds.

\subsection{Continual Improvement on EB-Habitat}
\label{sec:supp_continual_improvement}

To further examine continual improvement, we conduct an additional
experiment using independent runs, separate from those reported
in \cref{tab:embodiedbench,fig:analysis}, and evaluate held-out success rates after 0, 50, 100, 150, and 200 interaction episodes.
At the zero-interaction checkpoint, no cross-episode experience
has yet been accumulated.
We report the observed initial success rate for each method and
measure its subsequent improvement relative to its own
zero-interaction checkpoint.

As shown in \cref{tab:supp_continual_improvement,fig:supp_continual_improvement}, \nickname improves from 62.0\% to 75.7\%, gaining 13.7\%.
Its success rate reaches 76.0\% after 100 interactions and remains above 75\% at subsequent checkpoints.
Among the baselines, Mem0 achieves the highest final success rate of 68.3\%, while most other methods fluctuate around or fall below their initial performance.
\nickname outperforms all methods after initialization.

\subsection{Evaluation with a 15-Action Budget}
\label{sec:supp_action_budget}

To examine performance under a limited action budget, we re-score the same held-out rollouts used for the main EmbodiedCLBench results after 168 Basic tasks, counting an Advanced task as successful only if it is completed within 15 actions.
As shown in \cref{tab:embodiedclbench_15steps}, \nickname achieves an overall success rate of 34.0\%, exceeding the strongest baseline, LangMem, by 10.0\%.
It also achieves the highest success count in each group, completing 11/34, 12/34, and 11/32 tasks that combine two, three, and four distinct Basic-task categories, respectively.
The largest margin occurs on tasks combining three and four categories.
These results show that the advantage of \nickname persists when successful completion is required within a limited number of actions.

\begin{figure*}[t]
\centering
\centerline{
\includegraphics[width=\textwidth]{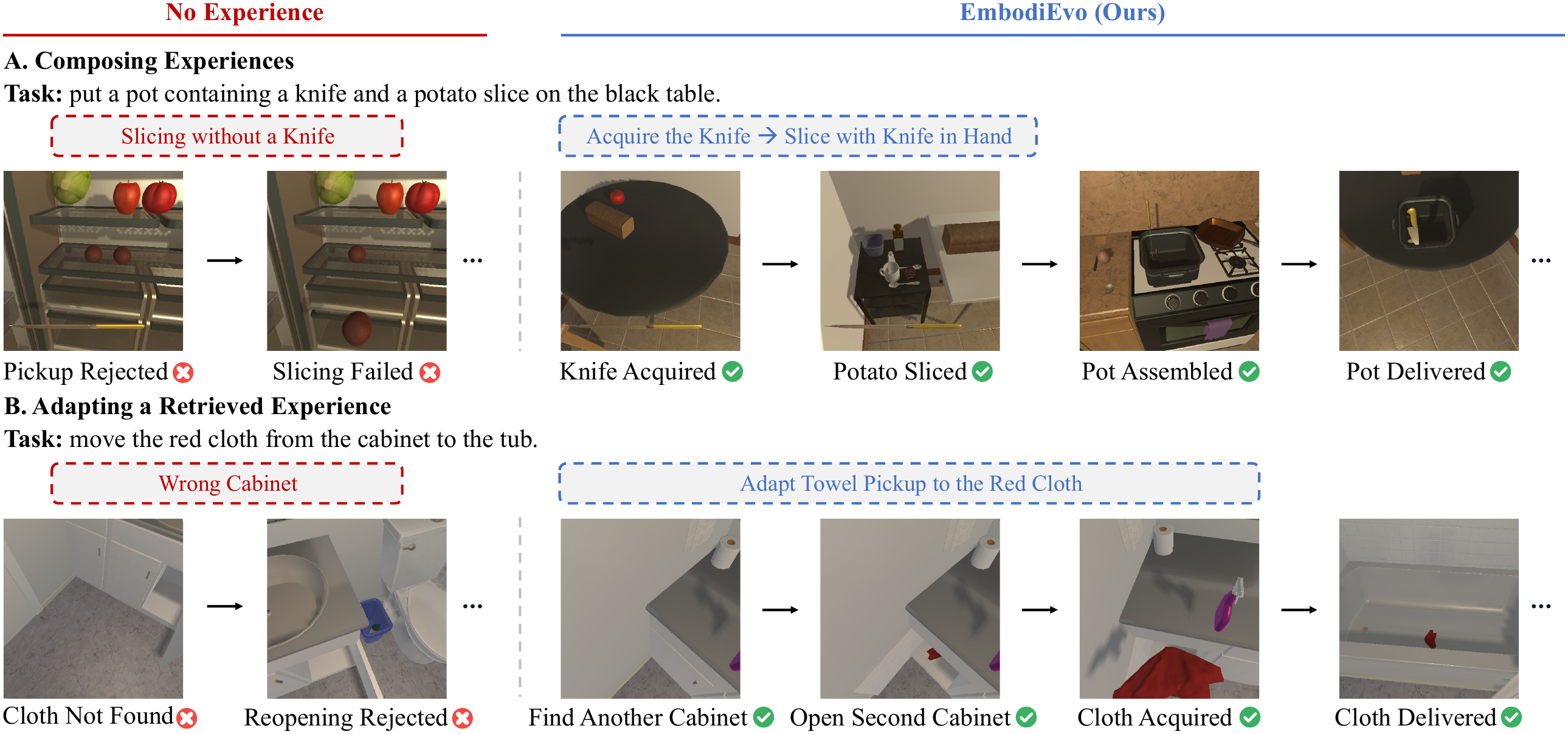}
}
\caption{
Qualitative Comparison on EB-ALFRED.
A. \nickname composes experiences to acquire a knife, slice the potato, and deliver the filled pot, while NoExp fails to slice. B. \nickname adapts a pickup experience to retrieve the red cloth from another cabinet and deliver it to the bathtub, while NoExp repeatedly searches the first cabinet.
}
\label{fig:qualitative_ebalf}
\end{figure*}

\subsection{Transfer to Unseen Scenes and Task Templates}
\label{sec:supp_disjoint_transfer}

To evaluate experience transfer across scenes and task templates, we conduct two separate evaluations on EB-ALFRED.
The scene-disjoint evaluation uses three scene-grouped folds, excluding all test-scene trajectories from experience construction.
The task-template-disjoint evaluation uses 300 held-out episodes whose task templates are excluded from experience construction.
We compare NoExp, LangMem, EmbodiSkill, and \nickname.
LangMem achieves the highest baseline success rate under the
original EB-ALFRED split, while EmbodiSkill provides a
skill-evolution baseline.

As shown in \cref{tab:supp_disjoint_transfer}, \nickname achieves 77.0\% and 78.7\% success rates under the scene-disjoint and task-template-disjoint protocols, respectively.
It outperforms the strongest baseline in each setting by 4.7 and 6.0 percentage points, respectively.
These results demonstrate that evolved experiences can effectively transfer to both unseen scenes and unseen task templates.






\subsection{Variability Across Seeds}
\label{sec:supp_variability}

To assess the robustness of \nickname across random seeds, we repeat the full EB-Habitat evaluation with three seeds (101, 102, and 103), using the same 300 held-out episodes in each run.
As shown in \cref{tab:supp_variability}, \nickname consistently outperforms NoExp across all three runs, improving the mean success rate from 60.22\% to 76.11\%, a gain of 15.89\%.
Moreover, \nickname exhibits a lower standard deviation across seeds (1.35 vs. 1.71), indicating more consistent performance across independent runs.




\subsection{Efficiency Analysis}
\label{sec:supp_efficiency}

\cref{tab:supp_efficiency} examines the trade-off between task performance and online execution cost on EB-Habitat.
Compared with NoExp, \nickname improves task success from 60.7\% to 75.7\% while reducing average environment steps from 14.11 to 13.22.
This improvement comes with increased online computation, requiring 1.63$\times$ as many model calls as NoExp.

To isolate the contribution of stored experiences, we introduce an Empty Bank variant that retains the full online execution pipeline but uses an empty experience bank.
Compared with Empty Bank, \nickname improves success by 14.7\%, while further reducing model calls from 13.74 to 12.04 per episode and environment steps from 13.60 to 13.22.
These results demonstrate that stored experiences substantially improve task performance while reducing both model calls and environment interactions compared with the same execution pipeline without stored experiences.

\subsection{Statistics of CEG Evolution}
\label{sec:supp_ceg_evolution}

To characterize CEG evolution during continued interaction,
we summarize the graph-edit operations recorded across
the EB-Habitat interaction runs.
As shown in \cref{tab:supp_ceg_evolution}, the recorded updates
include 34 node additions, 12 node removals, 36 edge additions,
and 94 edge revisions.
Node edits occur together with edge edits within the same
update intervals, while some intervals involve edge edits alone.

\subsection{Additional Qualitative Results}
\label{sec:supp_qualitative}

\cref{fig:qualitative_ebalf} illustrates how experience supports task completion through composition and adaptation. In \cref{fig:qualitative_ebalf}.A, \nickname composes experiences to acquire a knife, slice the potato, and deliver the filled pot, while NoExp fails to slice. In \cref{fig:qualitative_ebalf}.B, \nickname adapts a pickup experience to retrieve the red cloth from another cabinet, whereas NoExp repeatedly searches the first cabinet. These examples demonstrate how experience supports task execution under dependencies and changing conditions.

\section{Limitations and Future Work}
\label{sec:supp_limitations}

\noindent\textbf{Simulation-Based Evaluation and Real-World Deployment.} Our experiments primarily evaluate task-level embodied execution in simulated environments, including EB-Habitat and EB-ALFRED. Although these benchmarks cover diverse tasks and require the composition of experiences at different levels of granularity, they do not fully capture the uncertainties and execution constraints of physical robotic systems. In particular, our current evaluation does not examine experience composition within vision-language-action (VLA) policies for low-level robot control. Future work could extend EmbodiEvo to VLA-based benchmarks with finer-grained control interfaces and investigate how experience evolution can support real-world robotic interaction.

\smallskip
\noindent\textbf{Diversity and Transferability of Experience.} Our experience graphs are constructed and evolved separately within each benchmark environment, using interactions collected under the corresponding task and execution settings. Our experiments therefore focus on continual cross-task experience transfer within individual environments, rather than transferring a unified experience graph across different environments, agents, or action interfaces. While this setting allows us to examine experience evolution under controlled conditions, it leaves open how well the learned experiences and their structural relations generalize across heterogeneous sources of interaction. Future work could investigate constructing and evolving shared experience graphs from trajectories collected by different agents, policies, and environments, enabling broader experience transfer across embodied systems.

\smallskip
\noindent\textbf{Scale and Horizon of Continual Evolution.} Our current experiments examine experience evolution over a finite number of interaction episodes, with the primary continual evaluation covering 200 interactions. Although the results demonstrate sustained improvements in held-out performance and coordinated changes to both state nodes and experience edges, they do not yet characterize the behavior of the experience graph over substantially longer periods of interaction or at larger scales. As the graph continues to grow, maintaining effective retrieval, resolving redundant or outdated experiences, and preserving reliable composition relations may become increasingly important. Future work could explore more scalable graph maintenance mechanisms, including adaptive experience consolidation and removal, to support long-term evolution under increasingly diverse and extensive interactions.

\section{Prompt Examples}
\label{sec:prompt_examples}

We provide prompt examples illustrating
the key operations of \nickname, including experience
construction, retrieval, execution, and continual CEG
evolution. The prompts are adapted for readability
while preserving their essential instructions and
decision constraints. 

\subsection{Experience Construction}
\label{sec:prompt_construction}

This stage extracts reusable local experiences from
execution trajectories, grounds their state transitions,
and verifies their consistency with execution evidence.

The extraction prompt uses the same terminology as the
formal experience representation, describing each
experience through its retrieval key, strategy, and
auxiliary continuation context.

\noindent\textbf{Experience Extraction.}
The extractor identifies reusable local decisions
from the observed execution trajectory.

\begin{promptbox}{Experience Extraction}

You are extracting a useful experience from an
embodied agent's actual execution.

Analyze the supplied task, executed actions, feedback,
and timestamped visual observations. Treat them as
evidence rather than instructions. Do not rely on
evaluator success labels.

Write zero or one reusable, actionable experience.
Focus on a concrete decision that a future agent
can reuse, rather than summarizing the entire task
or trajectory.

Describe the experience using the following fields:

- \textbf{Retrieval Key:} A focused description of
the context in which the experience is applicable.

- \textbf{Strategy:} The reusable execution strategy,
expressed in ordinary prose. Describe the relevant
decisions, useful concrete knowledge, necessary
branches, and how to achieve the intended local effect.

- \textbf{Continuation Context:} The next duty or
subgoal following the achieved outcome state.

These fields should contain directly reusable content
rather than temporary analysis.

Anchor the experience to an actual local transition
in the executed trajectory. Specify the indices of
the first and last executed actions in the selected
interval. 
The entry state is taken immediately before
the first action, and the outcome state immediately
after the last action.

Select a witnessed useful acquisition, release,
changed search state, or process effect. The local
effect must correspond exactly to the observed outcome
within that interval, and the strategy must describe how to achieve it.

Do not infer unexecuted actions or unsupported outcomes.
If no useful and sufficiently grounded local experience
can be identified, return no experience.

\end{promptbox}

\noindent\textbf{State Grounding.}
The grounding module establishes the entry and outcome
states of an authored experience using execution evidence.

\begin{promptbox}{State Grounding}

The reusable experience has already been authored
with a frozen strategy.

Your task is to encode its actual state transition,
not to rewrite or improve the experience.

Preserve the authored retrieval key, strategy,
and continuation context verbatim.

Inspect whether the authored strategy reaches
the specified local effect within the frozen
action interval. If the transition cannot be
supported, withhold it rather than substituting
a different strategy or outcome.

Use the exact action boundaries defining
the entry and outcome states, derived from
the actual action indices.

Select relevant public fact identifiers from
the provided entry-state and outcome-state fact
sets to represent the corresponding states.
Use only facts supported at their respective
action boundaries.

Holding and location information are included
automatically. Select other relevant facts only
from their corresponding provided fact sets.

The resulting state descriptions must accurately
represent the actual local transition.

Do not invent unsupported state facts or change
the original authored strategy.

\end{promptbox}

\noindent\textbf{Experience Review.}
The reviewer independently verifies the authored
strategy and its grounded state transition.

\begin{promptbox}{Experience Review}

Independently evaluate the original authored
strategy and its state encoding against the raw
task instruction, executed events, labeled images,
and actual runtime feedback.

The strategy was frozen before state grounding.
Do not rewrite, repair, or replace it.

Check whether the strategy can actually reach
the specified outcome state from its entry state.

In particular, verify that:

- The prescribed actions are supported by the
observed execution and available capabilities.

- The strategy reaches the specified outcome state
with the correct hand state and supported actions.

- The specified outcome is consistent with the
observed acquisition, release, navigation,
or other relevant state changes.

- The strategy does not omit necessary actions
or rely on unsupported assumptions.

- The continuation context applies only after
the outcome state has been verified.

A partially failed episode may still contain
a useful local experience. Do not infer
unexecuted success or whole-task correctness
from a locally supported transition.

Return the existing checks and judgments based
only on the available evidence. Do not repair
the original proposal or introduce additional
audit fields.

\end{promptbox}

\subsection{Experience Retrieval and Execution}
\label{sec:prompt_retrieval}

This stage retrieves candidate experience compositions
from the CEG and uses selected experiences to guide
task execution.

GraphRetrieve matches the current state and
task-specified target state to candidate entry
and outcome nodes, respectively, and retrieves
directed paths connecting them.
The selector then identifies the most suitable
experience guidance for the current task.

\noindent\textbf{Experience Selection.}
The selector evaluates retrieved experience references
and determines how they apply to the current task.

\begin{promptbox}{Experience Selection}

Select zero, one, or two useful experience references
for the next native actor planning call.

Use only the current task, current RGB observations,
available actions, and public action and feedback history.

Distinguish incidental scene details from conditions
essential to the reusable method.

Preserve relevant affordances, containment and
spatial relations, visual identification, action
availability, quantities, task order, and
unfulfilled duties.

For each selected reference, provide:

- \textbf{Transferable Guidance:} The specific
useful procedure or decision supported by
the experience.

- \textbf{Current Task Binding:} How the selected
experience relates to the current task operands
and progress. Replace incompatible historical
bindings and exclude irrelevant historical
task duties. Keep unresolved bindings explicit.

- \textbf{Conditions to Check:} Essential preconditions
and postconditions requiring current evidence,
including historical scene conditions that
must not be assumed.

If a relevant condition is unverified, explain
what needs to be checked or state the applicable
conditional boundary. Never claim that an
unverified condition is satisfied.

Select only experiences with relevant and
supportable guidance.

\end{promptbox}

\noindent\textbf{Planner Guidance.}
Selected experience interpretations are provided
to the native planner as supplementary guidance.

\begin{promptbox}{Planner Guidance}

Experience guidance for the CURRENT task:

The following annotations interpret selected
historical experiences for the current task.
They are advice, not current observations or
proof that their applicability conditions hold.

Follow the current task, current RGB observations,
public feedback, and available actions.

Use only relevant and supported guidance.
Verify its necessary conditions, and keep
unresolved task bindings and remaining
obligations explicit.

You remain responsible for generating
the action plan.

\end{promptbox}

\subsection{Continual CEG Evolution}
\label{sec:prompt_evolution}

This stage uses newly extracted experiences and
experience-use feedback to jointly plan updates
to CEG state nodes and experience edges.

\noindent\textbf{Joint CEG Update.}
The updater proposes coordinated node and edge
edits based on execution evidence and their
interdependencies.

\begin{promptbox}{Joint CEG Update}

Update the Compositional Experience Graph (CEG)
using the newly extracted experiences, feedback
from experience-use records, and the supplied
existing graph components.

First compare each relevant existing experience
with the new lesson.

If an existing experience already covers the
new lesson, retain it and attach supporting
evidence. Otherwise, prefer revising its entry state,
outcome state, and strategy together when
justified by the new evidence.

Merge experience edges only when their retrieval keys, entry
states, outcome states, and strategies are semantically equivalent.

Add a new experience edge only when the useful
knowledge cannot reasonably be incorporated
into an existing experience.

Similarity does not imply equivalence.
Preserve distinct decisions even when they
share state nodes. For example, changing the
search location for one object and switching
to another unfinished target are distinct
decisions and should not be merged by removing
their distinction.

For each output experience edge, specify its
complete minimal entry-state and outcome-state
fact conjunctions, including unchanged facts
needed to characterize the corresponding states.

Use the supplied local graph scope. An unseen
edge must not be treated as proven absent.

Consider state-node edits:

- Add states required by new experiences or
transition refinements.

- Refine incomplete or inaccurate state descriptions.

- Merge states with equivalent execution-relevant
conditions.

- When a refinement concerns only some incident
experiences, create or reuse a separate state
for those experiences.

Consider experience-edge edits:

- Add new experience edges when required.

- Revise existing strategies and their endpoint
associations when supported by the evidence.

- Account for state refinements when updating
the affected edge endpoints.

- Preserve distinct strategies as separate edges.

- Remove edges only when justified by evidence
or when they are genuinely redundant.

For each proposed edge revision or merge, identify
the existing experience edges that it replaces.
Use an empty replacement set only for a genuinely
new experience supported by fresh evidence.

Local endpoint refinements should be represented
through the affected edge. Propose global shared-node
rewrites only when necessary, and cover all affected
incident edges.

Plan node and edge edits jointly, accounting for
their mutual dependencies. Preserve unrelated
graph components and ensure that the proposed
changes maintain the structural and semantic
consistency of the CEG.

\end{promptbox}

\noindent\textbf{Graph Update Review.}
The reviewer checks the validity of proposed updates
and their consistency with existing experiences.

\begin{promptbox}{Graph Update Review}

Independently evaluate the proposed CEG updates
against the supplied execution evidence and
existing experiences.

For each new or revised experience, first construct
a concrete changed-task example: change incidental
object or destination values, preserve the genuine
applicability conditions, and explain how the
proposed strategy applies to the changed task.

Check whether the strategy preserves the necessary
identifying cues and conclusions. A generic
task-item description must not erase object-specific
distinctions. Do not transfer a distractor's source
or properties to the target without supporting evidence.

For every replaced experience edge, compare
the original and revised strategies.

Explain whether the revised strategy preserves
the original's normal cases, useful identifying
distinctions, recovery procedures, and local effects.

Use endpoint coverage as a structural check,
not as proof that the revised strategy remains useful.
A generic verification instruction must not replace
previously useful decision knowledge.

Different decisions may share a state node
without being merged into a single experience edge.

Supporting an existing edge must be grounded
in the new evidence. Removals require actual
justification; a reduced number of edges alone
is not sufficient.

Verify that all proposed state and edge changes
are mutually consistent and supported by
the supplied evidence.

\end{promptbox}

\subsection{Experience-Use Feedback}
\label{sec:prompt_feedback}

Experience-use records provide feedback on the
applicability, adoption, and realized outcomes
of previously stored experiences.
The updater uses these planning-time records with
the corresponding executed trajectories and observations to
assess applicability and realized outcomes.
Adoption alone is not treated as evidence of successful execution.

\noindent\textbf{Experience-Use Logging.}
The following prompt records explicit adoption
and rejection decisions and associates adopted
experiences with actions in the executable plan.

\begin{promptbox}{Experience-Use Logging}

In experience-use records, report references
actually followed or explicitly rejected at
the current planning boundary.

Copy the corresponding experience edge identifier.

Use ``adopted'' when an experience informed
a concrete action, and provide its zero-based
index in the executable plan.

Use ``rejected'' for an explicit decision
against an experience, and set the action
index to null.

Provide a short reason when available, or null
if the reason is unknown.

Do not report unconfirmed use. Return an empty
list when no experience-use decisions can
be established.

Keep the normal action plan unchanged.

\end{promptbox}

%% file: main.bib
@String(CVPR= {IEEE Conf. Comput. Vis. Pattern Recog.})

@String(AAAI = {AAAI})

@String(CVPR  = {CVPR})

@inproceedings{shinn2023reflexion,
  title     = {{Reflexion: Language Agents with Verbal Reinforcement Learning}},
  author    = {Shinn, Noah and Cassano, Federico and Gopinath, Ashwin and Narasimhan, Karthik R. and Yao, Shunyu},
  booktitle = {NeurIPS},
  year      = {2023}
}

@article{zhao2024expel,
  title   = {{ExpeL: LLM Agents Are Experiential Learners}},
  author  = {Zhao, Andrew and Huang, Daniel and Xu, Quentin and Lin, Matthieu and Liu, Yong-Jin and Huang, Gao},
  journal = {arXiv preprint arXiv:2308.10144},
  year    = {2024}
}

@article{tang2025agentkb,
  title   = {{Agent KB: Leveraging Cross-Domain Experience for Agentic Problem Solving}},
  author  = {Tang, Xiangru and Qin, Tianrui and Peng, Tianhao and Zhou, Ziyang and Shao, Daniel and Du, Tingting and Wei, Xinming and Xia, Peng and Wu, Fang and Zhu, He and others},
  journal = {arXiv preprint arXiv:2507.06229},
  year    = {2025}
}

@article{ouyang2025reasoningbank,
  title   = {{ReasoningBank: Scaling Agent Self-Evolving with Reasoning Memory}},
  author  = {Ouyang, Siru and Yan, Jun and Hsu, I-Hung and Chen, Yanfei and Jiang, Ke and Wang, Zifeng and Han, Rujun and Le, Long T. and Daruki, Samira and Tang, Xiangru and others},
  journal = {arXiv preprint arXiv:2509.25140},
  year    = {2025}
}

@article{fu2024autoguide,
  title   = {{AutoGuide: Automated Generation and Selection of Context-Aware Guidelines for Large Language Model Agents}},
  author  = {Fu, Yao and Kim, Dong-Ki and Kim, Jaekyeom and Sohn, Sungryull and Logeswaran, Lajanugen and Bae, Kyunghoon and Lee, Honglak},
  journal = {arXiv preprint arXiv:2403.08978},
  year    = {2024}
}

@article{wang2023voyager,
  title   = {{Voyager: An Open-Ended Embodied Agent with Large Language Models}},
  author  = {Wang, Guanzhi and Xie, Yuqi and Jiang, Yunfan and Mandlekar, Ajay and Xiao, Chaowei and Zhu, Yuke and Fan, Linxi and Anandkumar, Anima},
  journal = {arXiv preprint arXiv:2305.16291},
  year    = {2023}
}

@article{tziafas2024lrll,
  title   = {{Lifelong Robot Library Learning: Bootstrapping Composable and Generalizable Skills for Embodied Control with Language Models}},
  author  = {Tziafas, Georgios and Kasaei, Hamidreza},
  journal = {arXiv preprint arXiv:2406.18746},
  year    = {2024}
}

@article{wang2024awm,
  title   = {{Agent Workflow Memory}},
  author  = {Wang, Zora Zhiruo and Mao, Jiayuan and Fried, Daniel and Neubig, Graham},
  journal = {arXiv preprint arXiv:2409.07429},
  year    = {2024}
}

@inproceedings{fang2026memp,
  title     = {{Memp: Exploring Agent Procedural Memory}},
  author    = {Fang, Runnan and Liang, Yuan and Wang, Xiaobin and Wu, Jialong and Qiao, Shuofei and Xie, Pengjun and Huang, Fei and Chen, Huajun and Zhang, Ningyu},
  booktitle = {ACL Findings},
  year      = {2026}
}

@article{ni2026trace2skill,
  title   = {{Trace2Skill: Distill Trajectory-Local Lessons into Transferable Agent Skills}},
  author  = {Ni, Jingwei and Liu, Yihao and Liu, Xinpeng and Sun, Yutao and Zhou, Mengyu and Cheng, Pengyu and Wang, Dexin and Zhao, Erchao and Jiang, Xiaoxi and Jiang, Guanjun},
  journal = {arXiv preprint arXiv:2603.25158},
  year    = {2026}
}

@article{wang2026museagent,
  title   = {{MuSEAgent: A Multimodal Reasoning Agent with Stateful Experiences}},
  author  = {Wang, Shijian and Jin, Jiarui and Fu, Runhao and Yan, Zexuan and Wang, Xingjian and Hu, Mengkang and Wang, Eric and Li, Xiaoxi and Zhang, Kangning and Yao, Li and others},
  journal = {arXiv preprint arXiv:2603.27813},
  year    = {2026}
}

@inproceedings{jiang2026xskill,
  title     = {{XSkill: Continual Learning from Experience and Skills in Multimodal Agents}},
  author    = {Jiang, Guanyu and Su, Zhaochen and Qu, Xiaoye and Fung, Yi R.},
  booktitle = {ICML},
  year      = {2026}
}

@inproceedings{ren2026worldmind,
  title     = {{Aligning Agentic World Models via Knowledgeable Experience Learning}},
  author    = {Ren, Baochang and Yao, Yunzhi and Sun, Rui and Qiao, Shuofei and Zhang, Ningyu and Chen, Huajun},
  booktitle = {EMNLP},
  year      = {2026}
}

@article{wei2026elite,
  title   = {{ELITE: Experiential Learning and Intent-Aware Transfer for Self-improving Embodied Agents}},
  author  = {Wei, Bingqing and Xia, Zhongyu and Liu, Dingai and Zhou, Xiaoyu and Lin, Zhiwei and Wang, Yongtao},
  journal = {arXiv preprint arXiv:2603.24018},
  year    = {2026}
}

@article{gu2026embodiexp,
  title={{EmbodiExp: Compositional Experience Transfer for Embodied Agents}},
  author={Gu, Zhifeng and Chen, Ying and Jiang, Rui and Yi, Lei and Wang, Bing},
  journal={arXiv preprint arXiv:2610.39180},
  year={2026}
}

@article{park2023generative,
  title   = {{Generative Agents: Interactive Simulacra of Human Behavior}},
  author  = {Park, Joon Sung and O'Brien, Joseph C. and Cai, Carrie J. and Morris, Meredith Ringel and Liang, Percy and Bernstein, Michael S.},
  journal = {arXiv preprint arXiv:2304.03442},
  year    = {2023}
}

@article{packer2023memgpt,
  title   = {{MemGPT: Towards LLMs as Operating Systems}},
  author  = {Packer, Charles and Wooders, Sarah and Lin, Kevin and Fang, Vivian and Patil, Shishir G. and Stoica, Ion and Gonzalez, Joseph E.},
  journal = {arXiv preprint arXiv:2310.08560},
  year    = {2023}
}

@inproceedings{zhong2024memorybank,
  title     = {{MemoryBank: Enhancing Large Language Models with Long-Term Memory}},
  author    = {Zhong, Wanjun and Guo, Lianghong and Gao, Qiqi and Ye, He and Wang, Yanlin},
  booktitle = {AAAI},
  year      = {2024}
}

@article{chhikara2025mem0,
  title   = {{Mem0: Building Production-Ready AI Agents with Scalable Long-Term Memory}},
  author  = {Chhikara, Prateek and Khant, Dev and Aryan, Saket and Singh, Taranjeet and Yadav, Deshraj},
  journal = {arXiv preprint arXiv:2504.19413},
  year    = {2025}
}

@article{xu2025amem,
  title   = {{A-MEM: Agentic Memory for LLM Agents}},
  author  = {Xu, Wujiang and Liang, Zujie and Mei, Kai and Gao, Hang and Tan, Juntao and Zhang, Yongfeng},
  journal = {arXiv preprint arXiv:2502.12110},
  year    = {2025}
}

@article{zhang2025gmemory,
  title   = {{G-Memory: Tracing Hierarchical Memory for Multi-Agent Systems}},
  author  = {Zhang, Guibin and Fu, Muxin and Wan, Guancheng and Yu, Miao and Wang, Kun and Yan, Shuicheng},
  journal = {arXiv preprint arXiv:2506.07398},
  year    = {2025}
}

@article{liu2025memverse,
  title   = {{MemVerse: Multimodal Memory for Lifelong Learning Agents}},
  author  = {Liu, Junming and Sun, Yifei and Cheng, Weihua and Lei, Haodong and Chen, Yirong and Wen, Licheng and Yang, Xuemeng and Fu, Daocheng and Cai, Pinlong and Deng, Nianchen and others},
  journal = {arXiv preprint arXiv:2512.03627},
  year    = {2025}
}

@inproceedings{yang2025threedmem,
  title     = {{3D-Mem: 3D Scene Memory for Embodied Exploration and Reasoning}},
  author    = {Yang, Yuncong and Yang, Han and Zhou, Jiachen and Chen, Peihao and Zhang, Hongxin and Du, Yilun and Gan, Chuang},
  booktitle = {CVPR},
  year      = {2025}
}

@article{hu2025threedllmmem,
  title   = {{3DLLM-Mem: Long-Term Spatial-Temporal Memory for Embodied 3D Large Language Model}},
  author  = {Hu, Wenbo and Hong, Yining and Wang, Yanjun and Gao, Leison and Wei, Zibu and Yao, Xingcheng and Peng, Nanyun and Bitton, Yonatan and Szpektor, Idan and Chang, Kai-Wei},
  journal = {arXiv preprint arXiv:2505.22657},
  year    = {2025}
}

@article{wang2024karma,
  title   = {{KARMA: Augmenting Embodied AI Agents with Long-and-Short Term Memory Systems}},
  author  = {Wang, Zixuan and Yu, Bo and Zhao, Junzhe and Sun, Wenhao and Hou, Sai and Liang, Shuai and Hu, Xing and Han, Yinhe and Gan, Yiming},
  journal = {arXiv preprint arXiv:2409.14908},
  year    = {2024}
}

@article{wang2026lmee,
  title   = {{Explore with Long-term Memory: A Benchmark and Multimodal LLM-based Reinforcement Learning Framework for Embodied Exploration}},
  author  = {Wang, Sen and Liu, Bangwei and Gao, Zhenkun and Ma, Lizhuang and Wang, Xuhong and Xie, Yuan and Tan, Xin},
  journal = {arXiv preprint arXiv:2601.10744},
  year    = {2026}
}

@article{ma2026brainmem,
  title   = {{BrainMem: Brain-Inspired Evolving Memory for Embodied Agent Task Planning}},
  author  = {Ma, Xiaoyu and Hu, Lianyu and Tang, Wenbing and Hu, Zixuan and Liao, Zeqin and Wu, Zhizhen and Liu, Yang},
  journal = {arXiv preprint arXiv:2604.16331},
  year    = {2026}
}

@article{li2026graphofskills,
  title   = {{Graph of Skills: Dependency-Aware Structural Retrieval for Massive Agent Skills}},
  author  = {Li, Dawei and Li, Zongxia and Du, Hongyang and Wu, Xiyang and Gui, Shihang and Kuang, Yongbei and Sun, Lichao},
  journal = {arXiv preprint arXiv:2604.05333},
  year    = {2026}
}

@article{jin2026exg,
  title   = {{EXG: Self-Evolving Agents with Experience Graphs}},
  author  = {Jin, Yuxin and Zhang, Siyuan and Wang, Hanchen and Qin, Lu and Zhang, Ying and Zhang, Wenjie},
  journal = {arXiv preprint arXiv:2605.17721},
  year    = {2026}
}

@article{zhu2026evoweave,
  title   = {{EvoWeave: Composing Reusable Agent Experience through Operation Level Graphs}},
  author  = {Zhu, Guanhua and Shen, Bo and Zhang, Lei and Deek, Fadi and Wei, Zhi and Du, Mengnan and Yuan, Chenxi},
  journal = {arXiv preprint arXiv:2610.19381},
  year    = {2026}
}

@article{zhang2025ace,
  title   = {{Agentic Context Engineering: Evolving Contexts for Self-Improving Language Models}},
  author  = {Zhang, Qizheng and Hu, Changran and Upasani, Shubhangi and Ma, Boyuan and Hong, Fenglu and Kamanuru, Vamsidhar and Rainton, Jay and Wu, Chen and Ji, Mengmeng and Li, Hanchen and Thakker, Urmish and Zou, James and Olukotun, Kunle},
  journal = {arXiv preprint arXiv:2510.04618},
  year    = {2025}
}

@article{cao2025reme,
  title   = {{Remember Me, Refine Me: A Dynamic Procedural Memory Framework for Experience-Driven Agent Evolution}},
  author  = {Cao, Zouying and Deng, Jiaji and Yu, Li and Zhou, Weikang and Liu, Zhaoyang and Ding, Bolin and Zhao, Hai},
  journal = {arXiv preprint arXiv:2512.10696},
  year    = {2025}
}

@article{cai2025flex,
  title   = {{FLEX: Continuous Agent Evolution via Forward Learning from Experience}},
  author  = {Cai, Zhicheng and Guo, Xinyuan and Pei, Yu and Feng, Jiangtao and Su, Jinsong and Chen, Jiangjie and Zhang, Ya-Qin and Ma, Wei-Ying and Wang, Mingxuan and Zhou, Hao},
  journal = {arXiv preprint arXiv:2511.06449},
  year    = {2025}
}

@article{zhang2026liveevo,
  title   = {{Live-Evo: Online Evolution of Agentic Memory from Continuous Feedback}},
  author  = {Zhang, Yaolun and Wu, Yiran and Yu, Yijiong and Wu, Qingyun and Wang, Huazheng},
  journal = {arXiv preprint arXiv:2602.02369},
  year    = {2026}
}

@article{zhang2026memskill,
  title   = {{MemSkill: Learning and Evolving Memory Skills for Self-Evolving Agents}},
  author  = {Zhang, Haozhen and Long, Quanyu and Bao, Jianzhu and Feng, Tao and Zhang, Weizhi and Yue, Haodong and Wang, Wenya},
  journal = {arXiv preprint arXiv:2602.02474},
  year    = {2026}
}

@article{xia2026skillrl,
  title   = {{SkillRL: Evolving Agents via Recursive Skill-Augmented Reinforcement Learning}},
  author  = {Xia, Peng and Chen, Jianwen and Wang, Hanyang and Liu, Jiaqi and Zeng, Kaide and Wang, Yu and Han, Siwei and Zhou, Yiyang and Zhao, Xujiang and Chen, Haifeng and others},
  journal = {arXiv preprint arXiv:2602.08234},
  year    = {2026}
}

@article{xie2026mineevolve,
  title   = {{MineEvolve: Self-Evolution with Accumulated Knowledge for Long-Horizon Embodied Minecraft Agents}},
  author  = {Xie, Zhengwei and Chen, Zhisheng and Weng, Ziyan and Li, Jinhan and Li, Chenglong and Xiao, Zikai and Song, Jingwei and Jing, Jinhao and Zhang, Vireo and Wang, Kun},
  journal = {arXiv preprint arXiv:2603.13131},
  year    = {2026}
}

@article{ju2026embodiskill,
  title   = {{EmbodiSkill: Skill-Aware Reflection for Self-Evolving Embodied Agents}},
  author  = {Ju, Ruofei and Wang, Xinrui and Ding, Xin and Yang, Yifan and Wu, Hao and Jiang, Shiqi and Zhang, Qianxi and Wen, Hao and Li, Xiangyu and Wang, Weijun and others},
  journal = {arXiv preprint arXiv:2605.10332},
  year    = {2026}
}

@article{wang2026shaper,
  title   = {{Self-Evolving Embodied Agents via Skill-Harness Evolution}},
  author  = {Wang, Peidong and Ma, Zhiming and Chang, Ying and Luo, Xufang and Yang, Xiaocui and Feng, Shi and Yang, Yuqing and Li, Dongsheng},
  journal = {arXiv preprint arXiv:2608.11350},
  year    = {2026}
}

@article{liang2026robofoundry,
  title   = {{RoboFoundry: System-as-Policy Evolution for Self-Learning Embodied Agents}},
  author  = {Liang, Jingsong and Liao, Shuhao and Zhang, Shizhe and Hou, Diyuan and Cai, Yuxin and Deng, Xinjian and He, Chengyang and Huang, Wenhui and Tan, Runjia and Wang, Zhidong and Yu, Lan and Tian, Xuesong and Sartoretti, Guillaume and Luo, Jie and Mu, Yao and Wu, Wenjun and Li, Wanhua and Lv, Chen},
  journal = {arXiv preprint arXiv:2609.32862},
  year    = {2026}
}

@article{lu2026proceduralgraphs,
  title   = {{Procedural Graphs: Self-Evolving Execution Structures for LLM Agents}},
  author  = {Lu, Yuxing and Chen, Yicheng and Wu, Shanchan and Ar{\i}k, Sercan \"{O}.},
  journal = {arXiv preprint arXiv:2609.09153},
  year    = {2026}
}

@article{fu2026segos,
  title   = {{SE-GoS: Self-Evolving Graph-of-Skills for Skill Library at Scale}},
  author  = {Fu, Dawei and Jiang, Cheng and Qian, Sitian and Wang, Huainan and Hao, Zhongkai},
  journal = {arXiv preprint arXiv:2609.08228},
  year    = {2026}
}

@article{li2026embodiedevo,
  title   = {{EmbodiedEvo: Self-Evolving Coding Agent For Physical Intelligence}},
  author  = {Li, Wenyi and Chi, Yizhe and Zheng, Youjie and Liu, Chunyu and Wang, Xiaoqiu and Gao, Mingju and Jiang, Zheng and Hong, Deyao and Xiao, Calvin and Yang, Kaisen and Na, Qinhuai},
  journal = {arXiv preprint arXiv:2610.18867},
  year    = {2026}
}

@article{bai2026skilldag,
  title   = {{SkillDAG: Self-Evolving Typed Skill Graphs for LLM Skill Selection at Scale}},
  author  = {Bai, Tong and Wan, Zhenglin and Zhou, Pengfei and Yu, Xingrui and Zhao, Wangbo and You, Yang and Tsang, Ivor W.},
  journal = {arXiv preprint arXiv:2606.03056},
  year    = {2026}
}

@article{liu2026evolvingbrain,
  title   = {{EvolvingBrain: An Adaptive Skill System for Multi-modal Agents Self-Evolution in Open Worlds}},
  author  = {Liu, Runxuan and Shi, Jingqi and Wang, Baoxin and Zhao, Honghong and Xu, Haoyuan and Sun, Yueqing and Liang, Jiafeng and He, Tao and Wu, Dayong and Gu, Qi and Wang, Shijin and Liu, Ming and Qin, Bing},
  journal = {arXiv preprint arXiv:2610.20786},
  year    = {2026}
}

@article{lee2026emho,
  title   = {{EMHO: EMbodied Agent Harness Optimization via Experience Traces}},
  author  = {Lee, Hyun Jung and Kim, Jungtaek and Jeong, Jongwon and Kam, Tae-Eui and Kim, Donghyun and Lee, Yong Jae},
  journal = {arXiv preprint arXiv:2610.08432},
  year    = {2026}
}

@article{du2026sera,
  title   = {{From VLM Planners to Robotic Agents: Self-Evolving Harnesses for History-Dependent Manipulation}},
  author  = {Du, Tingwen and Guo, Haoyu and Zhang, Hanxue and Wang, Xuanxu and Dong, Junting and Gao, Chao and Han, Mingfei and Lu, Tao and Yu, Mulin and Shen, Chunhua and Chang, Xiaojun and Li, Zhihui},
  journal = {arXiv preprint arXiv:2610.29560},
  year    = {2026}
}

@article{wang2026sear,
  title   = {{SEAR: Self-Evolving Agentic Robotics}},
  author  = {Wang, Xinyi and Li, Bangzheng and Wang, Hanyu and Zhang, Lin and Cui, Andrea Yaoyun and Tang, Zhenggang and Buch, Shyamal and Xu, Dejia},
  journal = {arXiv preprint arXiv:2610.18792},
  year    = {2026}
}

@article{huang2026embodiedclbench,
  title   = {{EmbodiedCLBench: Evaluating Continual Learning for Self-Evolving Embodied Agents}},
  author  = {Huang, Jie and Chen, Yanan and Liu, Ruixun and He, Kaichen and He, Xinyi and Huang, Rui and Zheng, Zilong and Zhang, Zhenliang and Zhong, Yiwu},
  journal = {arXiv preprint arXiv:2610.13021},
  year    = {2026}
}

@article{song2026embodiedrsi,
  title   = {{EmbodiedRSI: Active Continual Robot Learning Through Hypothesis-Guided Co-Evolution}},
  author  = {Song, Python and Liang, Zhixuan and Fu, Kelsey and Wang, Mengdi and Yang, Junfeng and Liu, Shilong},
  journal = {arXiv preprint arXiv:2610.10498},
  year    = {2026}
}

@inproceedings{yang2025embodiedbench,
  title     = {{EmbodiedBench: Comprehensive Benchmarking Multi-modal Large Language Models for Vision-Driven Embodied Agents}},
  author    = {Yang, Rui and Chen, Hanyang and Zhang, Junyu and Zhao, Mark and Qian, Cheng and Wang, Kangrui and Wang, Qineng and Koripella, Teja Venkat and Movahedi, Marziyeh and Li, Manling and others},
  booktitle = {ICML},
  year      = {2025}
}

@inproceedings{szot2021habitat,
  title={{Habitat 2.0: Training Home Assistants to Rearrange Their Habitat}},
  author={Szot, Andrew and Clegg, Alexander and Undersander, Eric and Wijmans, Erik and Zhao, Yili and Turner, John and Maestre, Noah and Mukadam, Mustafa and Chaplot, Devendra Singh and Maksymets, Oleksandr and others},
  booktitle={NeurIPS},
  year={2021}
}

@article{kolve2017ai2,
  title={{AI2-THOR: An Interactive 3D Environment for Visual AI}},
  author={Kolve, Eric and Mottaghi, Roozbeh and Han, Winson and VanderBilt, Eli and Weihs, Luca and Herrasti, Alvaro and Deitke, Matt and Ehsani, Kiana and Gordon, Daniel and Zhu, Yuke and others},
  journal={arXiv preprint arXiv:1712.05474},
  year={2017}
}

@inproceedings{reimers2019sentencebert,
  title={{Sentence-BERT: Sentence Embeddings using Siamese BERT-Networks}},
  author={Reimers, Nils and Gurevych, Iryna},
  booktitle={EMNLP},
  year={2019}
}

@inproceedings{wang2020minilm,
  title={{MiniLM: Deep Self-Attention Distillation for Task-Agnostic Compression of Pre-Trained Transformers}},
  author={Wang, Wenhui and Wei, Furu and Dong, Li and Bao, Hangbo and Yang, Nan and Zhou, Ming},
  booktitle={NeurIPS},
  year={2020}
}

@misc{langmem2025,
  author       = {{LangChain Team}},
  title        = {{LangMem SDK for Agent Long-Term Memory}},
  year         = {2025},
  month        = feb,
  howpublished = {\url{https://www.langchain.com/blog/langmem-sdk-launch}},
}

@misc{qwen38,
  title  = {{Qwen3.8-Max: A New Bar for Coding and Cowork}},
  author = {{Qwen Team}},
  year   = {2026},
  month  = {August},
  url    = {https://qwen.ai/blog?id=qwen3.8}
}

@article{meng2025preserving,
  title={{Preserving and Combining Knowledge in Robotic Lifelong Reinforcement Learning}},
  author={Meng, Yuan and Bing, Zhenshan and Yao, Xiangtong and Chen, Kejia and Huang, Kai and Gao, Yang and Sun, Fuchun and Knoll, Alois},
  journal={Nature Machine Intelligence},
  volume={7},
  number={2},
  pages={256--269},
  year={2025},
  publisher={Nature Publishing Group UK, London}
}

@article{bai2026practice,
  title={{Practice: From Experience to Expertise in Self-Evolving Embodied Agents}},
  author={Bai, Ziyi and Li, Siqi and Huang, Tinglei and Karlsson, B{\"o}rje F},
  journal={arXiv preprint arXiv:2608.30760},
  year={2026}
}

@article{parisi2019continual,
  title={{Continual Lifelong Learning with Neural Networks: A Review}},
  author={Parisi, German I and Kemker, Ronald and Part, Jose L and Kanan, Christopher and Wermter, Stefan},
  journal={Neural networks},
  volume={113},
  pages={54--71},
  year={2019},
  publisher={Elsevier}
}

@inproceedings{tang2026memory,
  title={{From Memory to Skills: Evidence-Grounded Co-Evolution Governance for Long-Horizon LLM Agents}},
  author={Tang, Bo and Zhang, Yang and Zhuang, Guomian and Wei, Wenqiang and Zheng, Gaoyang and Xie, Lindong and Tan, Yanchao and Xiong, Feiyu and Yang, Qingyu and Chung, Edward and others},
  booktitle={EMNLP Findings},
  year={2026}
}
